\documentclass[lettersize,journal]{IEEEtran}
\usepackage{amsmath,amsfonts}
\usepackage{amssymb}
\usepackage{algorithm}
\usepackage{algorithmic}
\usepackage{array}
\usepackage[caption=false,font=footnotesize]{subfig}
\usepackage{textcomp}
\usepackage{stfloats}
\usepackage{multirow}
\usepackage{url}
\usepackage{verbatim}
\usepackage{graphicx}
\usepackage[table]{xcolor} 
\usepackage{cite}
\usepackage{upgreek}
\usepackage{bm}
\usepackage{booktabs}

\usepackage[colorlinks=true, linkcolor=blue, citecolor=red, urlcolor=magenta]{hyperref}

\def\BibTeX{{\rm B\kern-.05em{\sc i\kern-.025em b}\kern-.08em
    T\kern-.1667em\lower.7ex\hbox{E}\kern-.125emX}}
\usepackage{balance}
\begin{document}
\title{HU2NUT: Human-Aware Humanoid Navigation Over Uneven Terrain via Hierarchical Deep Reinforcement Learning}
\author{Wei Zhu, Zhongkai Gu, Irfan Tito Kurniawan, and Mitsuhiro Hayashibe
\thanks{The authors are with the Department of Robotics, Graduate School of Engineering, Tohoku University, 980-8579, Sendai, Japan. {\tt\small zhu.wei.c1@tohoku.ac.jp}}
\thanks{Project website: \url{https://tohoku-neurobotics.github.io/hu2nut.github.io/}. The code will be released soon.}}

\maketitle

\begin{abstract}
This article introduces HU2NUT, a hierarchical deep reinforcement learning (H-DRL) framework for HUman-aware HUmanoid Navigation over Uneven Terrain. Conventional humanoid navigation frameworks plan motions on simplified robot models, neglecting the low-level whole-body dynamics and the roughness of the terrain, while locomotion controllers trained with pure DRL tend to produce unnatural gaits. We propose a two-stage training framework comprising four learning pipelines. In the first stage, a low-level locomotion teacher policy is trained with imitation-based DRL, in which privileged terrain information and human motion primitives (MPs) guide the locomotion, and a student policy that uses only proprioceptive observation is distilled from it for real-world deployment; in parallel, a high-level navigation policy is trained directly on sequential LiDAR scans, which improves both its navigation performance and its sim-to-real transferability thanks to the simplified perception in the real world. In the second stage, we extend the navigation policy with the states of the student policy and train it on the full-body humanoid model in uneven, human-populated environments. Extensive benchmarks demonstrate the effectiveness of each policy, and hardware experiments on a Unitree G1 humanoid confirm the sim-to-real transferability.
\end{abstract}


\section{Introduction}

\IEEEPARstart{H}{umanoid} robots have great potential to integrate into human society: their anthropomorphic morphology and versatility allow them to perform diverse everyday tasks. While whole-body loco-manipulation has been widely studied \cite{gu2026humanoid}, human-aware navigation is key to large-scale applications in public spaces, such as last-mile delivery and restaurant service.

Human-aware navigation has typically been deployed on wheeled mobile robots \cite{francis2025principles}, which are easier to stabilize and control than humanoids but are generally restricted to flat terrain. Recent studies on human-aware humanoid navigation \cite{shamsah2025socially, zhu2026emotion} likewise remain confined to flat surfaces and often rely on model-based whole-body control (WBC), which generates unnatural gaits and is fragile to disturbances; the complete decoupling of the high-level planner from the low-level WBC further degrades navigation through inaccurate command tracking and neglected physical constraints.

Meanwhile, existing locomotion controllers, whether model-based or trained with pure deep reinforcement learning (DRL), frequently produce unnatural, mechanical gaits \cite{gu2026humanoid}. On the navigation side, methods based on model predictive control (MPC) are overly conservative and computationally expensive \cite{de2024topology, han2025direct}, reactive approaches are prone to oscillatory trajectories \cite{helbing1995social, van2011reciprocal}, and DRL-based pipelines \cite{mavrogiannis2023core} typically assume fully known environments, requiring the preferred and actual velocities of the humans, which are difficult to estimate in the real world. Frameworks that instead rely entirely on raw sensor observations degrade significantly under strict hardware limitations and the robot's kinodynamic constraints, and the sim-to-real gap further hinders robust deployment.

\begin{figure}[!t]
	\centering
	\small
	\includegraphics[width=8.5cm]{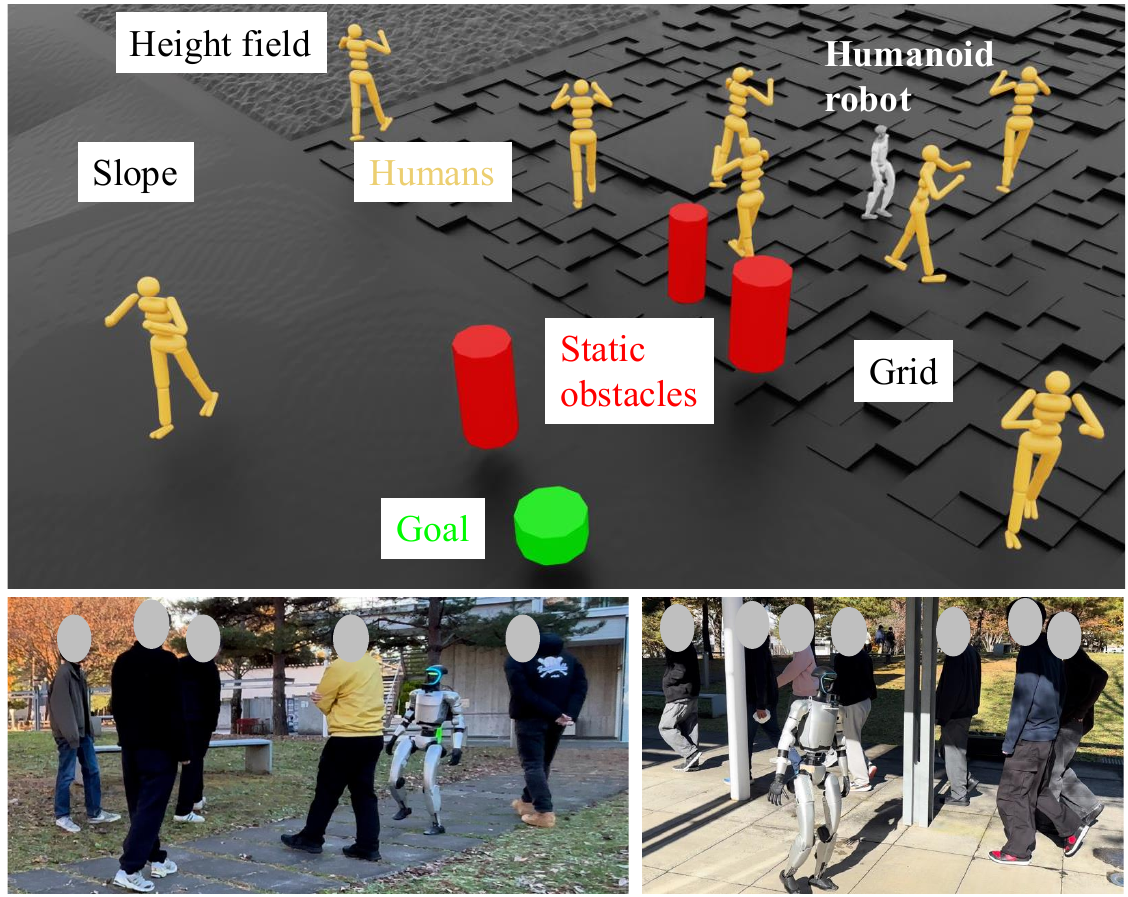}
	\caption{Human-aware humanoid navigation over uneven terrain. Top: a simulation scenario; bottom: real-world experiments.}
	\label{introductionFigure}
\end{figure}

In this work, we propose \textbf{HU2NUT}: \textbf{HU}man-aware \textbf{HU}manoid \textbf{N}avigation over \textbf{U}neven \textbf{T}errain, a hierarchical DRL framework that unifies navigation and locomotion through two-stage training. Throughout this article, \emph{human-aware} denotes \emph{human interaction awareness}: the policy anticipates how nearby pedestrians move and interact --- with the robot and with each other --- from its temporal observations, and yields or detours early, rather than treating people as generic dynamic obstacles. In the first stage, we independently train a human-gait-aware locomotion policy on uneven terrain and a human-interaction-aware navigation policy in crowded environments, the latter on a simplified differential-drive model. To promote natural locomotion, we take real human gait references and vary their frequencies to generate an augmented imitation dataset, termed motion primitives (MPs), which guides policy learning. A privileged teacher locomotion policy is trained with explicit terrain observations and then distilled into a student policy that uses only proprioceptive observations, for sim-to-real deployment. In parallel, a separate DRL navigation policy is trained on temporal sequences of LiDAR scans without relying on fully known human states, thereby facilitating sim-to-real transfer. In the second stage, we bridge locomotion and navigation by retraining an extended navigation policy. This unified policy integrates the humanoid's proprioceptive feedback, implicit terrain features and a fall penalty, so that the humanoid achieves human-aware navigation and robust locomotion over uneven terrain at the same time (see Fig.~\ref{introductionFigure}).

The main contributions of this article are as follows.

\begin{itemize}

\item \textbf{Terrain- and Human-Gait-Aware Locomotion via Imitation-Based DRL:} By generalizing flat-terrain, single-speed motion data to irregular terrain and a broad range of commanded velocities, our low-level imitation-based DRL framework produces natural and energy-efficient humanoid locomotion over uneven terrain.

\item \textbf{Human-Interaction-Aware Navigation with Sequential LiDAR Scans:} We develop a high-level navigation policy that maps temporal sequences of LiDAR scans directly to velocity commands, which improves human-aware navigation performance and facilitates sim-to-real transfer.

\item \textbf{Extended Humanoid Navigation via Policy Unification:} We train a humanoid navigation policy that unifies high-level planning and low-level control. By incorporating proprioceptive observations, implicit terrain features and an explicit fall penalty, the unified framework addresses human-aware navigation and terrain-adaptive locomotion together in crowded and uneven environments.

\item \textbf{Benchmarks and Hardware Validation:} Our locomotion policy reduces the energy expenditure by up to $60\%$ compared with pure-DRL controllers and the yaw-rate tracking error by $45$--$80\%$ compared with other imitation-based DRL frameworks; our navigation policy reaches a $99.4\%$ success rate, at least $6.6$ percentage points above $11$ state-of-the-art model-based, reactive and DRL-based baselines; and the unified policies raise the success rate by $7.1$--$7.5$ percentage points over a reactive planner on the same gaits, while approaching pedestrians least threateningly: they are on a collision course with a pedestrian in the fewest planning steps (danger frequency $2.55$--$2.62\%$ vs.\ $3.40$--$4.82\%$) among the decoupled, reactive and DRL baselines. Zero-shot sim-to-real transfer is validated on a Unitree G1 humanoid in crowded and uneven real-world environments.

\end{itemize}

The remainder of this article reviews related work (Section~\ref{related_work}), introduces the framework and problem formulation (Section~\ref{overall_framework}), and details the locomotion controller (Section~\ref{humanoid_locomotion}), the navigation policy (Section~\ref{human_aware_navigation}) and their unification (Section~\ref{unified_humanoid_navigation}). Sections~\ref{simulation_evaluations_locomotion}--\ref{simulation_evaluations_unify} evaluate the locomotion, navigation and unified policies in simulation, Section~\ref{hardware_implementations} presents the hardware experiments, and Sections~\ref{discussions} and~\ref{conclusions} discuss the limitations and conclude the article.

\section{Related Work} \label{related_work}
We first review humanoid navigation and locomotion, and then human-aware navigation methods developed for wheeled mobile robots, given their wide deployment in public spaces.

\subsection{Humanoid Navigation}
Early research on humanoid navigation focused on static environments \cite{garimort2011humanoid, maier2013integrated, shamsah2023integrated}: obstacles are predefined in an occupancy grid map or extracted from visual observations, footstep sequences are planned with simplified models such as the linear inverted pendulum (LIP) \cite{kajita2001linear}, and WBC computes the joint configurations that realize the planned footsteps. The navigation performance therefore remains constrained by the kinodynamic capabilities of the specific WBC framework and of the actuators. Planning collision-avoidance trajectories on the full humanoid model accounts better for these limits \cite{zhu2026emotion, lobos2018visual}, but such footstep planning methods remain restricted to flat ground.

Driven by service applications, humanoid social navigation has recently gained traction \cite{zhu2026emotion, shamsah2025socially, mu2026social}. However, MPC-based planners \cite{shamsah2025socially} are computationally expensive, current DRL-based pipelines \cite{zhu2026emotion} consider only kinematic constraints, and strategies that completely decouple the high-level planner from the low-level controller \cite{mu2026social} overlook the robot's physical capabilities and are prone to execution failures. Finally, none of these approaches can handle rough, uneven terrain.

\subsection{Humanoid Locomotion}
Humanoid locomotion on challenging terrain has advanced rapidly with DRL and high-throughput physics simulators such as MuJoCo \cite{todorov2012mujoco} and Isaac Sim \cite{mittal2025isaac}. Pure DRL pipelines achieve impressive locomotion over highly uneven terrain \cite{cui2024adapting, wu2025learn, long2025learning, sun2025learning}, but eliciting desired behaviors through reward shaping alone is time-consuming and relies heavily on domain expertise, and without explicit motion priors the resulting gaits are visibly unnatural and potentially energy-inefficient.

Recent works therefore combine imitation learning with DRL so that humanoids acquire natural, human-like motions \cite{tang2024humanmimic, huang2025think, zhang2025natural, fu2026human, huang2026beyond}. However, such methods typically generalize poorly beyond the demonstrated motions, and because human reference data are almost exclusively captured on flat ground, a significant domain gap restricts their applicability to uneven terrain. An open challenge is to synthesize motion patterns beyond the original dataset while minimizing the reliance on extensive reference data, which are laborious and expensive to collect and post-process.

\subsection{Human-Aware Navigation for Wheeled Robots}
While humanoid navigation in interactive environments remains underexplored, an extensive literature exists for wheeled mobile robots, owing to their simpler kinematics and dynamics. Reactive motion planners, such as the dynamic window approach (DWA) \cite{fox2002dynamic, dobrevski2024dynamic}, the social force model (SFM) \cite{helbing1995social, ferrer2014proactive} and optimal reciprocal collision avoidance (ORCA) \cite{van2011reciprocal, alonso2013optimal, guo2021vr, martinez2025avocado}, are computationally cheap, but DWA's short projection horizon makes it myopic, SFM is prone to the ``freezing robot'' problem in dense crowds, and ORCA assumes that all agents act rationally and reciprocally, which often fails in real-world scenarios.

To blend into human-populated spaces, a robot must anticipate rather than merely react, which has motivated model-based approaches such as MPC. SICNav (Safe and Interactive Crowd Navigation) \cite{samavi2025safe} formulates a bilevel nonlinear MPC problem that models each pedestrian with ORCA and embeds these models as constraints in the local planner; topology-driven MPC (T-MPC) \cite{de2024topology} adds a global planner that identifies distinct trajectories from the topology of the dynamic collision-free space; and NeuPAN (Neural Proximal Alternating-minimization Network) \cite{han2025direct} removes the assumption of fully known obstacle states by mapping raw point clouds to a latent distance space that feeds a differentiable MPC-based motion generator. Nevertheless, MPC-based social navigation incurs heavy computational costs for real-time multi-agent optimization, is susceptible to local minima, which causes visible hesitation or chattering, and tends to be overly conservative under the unpredictable, non-cooperative behavior of real humans.

Learning-based approaches instead acquire social norms from data. Imitation learning extracts policies from human demonstrations, e.g., the large-scale SCAND dataset \cite{karnan2022socially}, but behavior cloning suffers from distribution shift; SocialNav \cite{chen2026socialnav} therefore refines a cloned policy with DRL, yet demonstration-driven approaches still struggle to capture the full complexity of human-robot interactions. Inverse reinforcement learning infers a latent reward from expert trajectories \cite{kretzschmar2016socially, kathuria2025learning}, but is computationally expensive, suffers from reward ambiguity and lacks safety guarantees when demonstrations are suboptimal.

DRL removes the demonstration bottleneck through millions of trial-and-error interactions in simulation. Early frameworks, however, assumed fully known human states and shared kinematics between the ego-agent and the pedestrians: CADRL \cite{chen2017decentralized} modeled only pairwise interactions, and subsequent pipelines such as SARL \cite{chen2019crowd}, RGL \cite{chen2020relational} and DSRNN \cite{liu2021decentralized} captured human-human and human-robot interactions with attention mechanisms, graph neural networks or spatio-temporal recurrent networks. To remove the idealized state assumption, other methods map raw sensor observations, often temporal stacks of LiDAR scans, directly to actions \cite{jin2020mapless, fan2020distributed}: LNDNL \cite{zhu2024learn} processes scans with recurrent networks, and 2D grid representations enable CNNs \cite{zhu2026emotion} and contrastive learning \cite{zhu2023autonomous}. However, these frameworks degrade significantly under strict kinodynamic constraints, and the discrepancies between simulated and real sensor data compromise sim-to-real generalization. Hybrid frameworks fuse tracked pedestrian states with raw scans, e.g., DRL-VO \cite{xie2023drl} with separate pedestrian and obstacle grids and the heterogeneous graph transformer HEIGHT \cite{liu2025height}, but depend on reliable upstream tracking and velocity estimation, which are difficult to maintain in unconstrained real-world deployment.

\section{Framework and Problem Formulation} \label{overall_framework}

This section first presents an overview of our framework for human-aware humanoid navigation over uneven terrain. We then formulate the navigation task as multiple partially observable Markov decision processes (POMDPs) and solve them using a hierarchical DRL framework.

\begin{figure*}[!t]
	\centering
	\small
	\includegraphics[width=17.0cm]{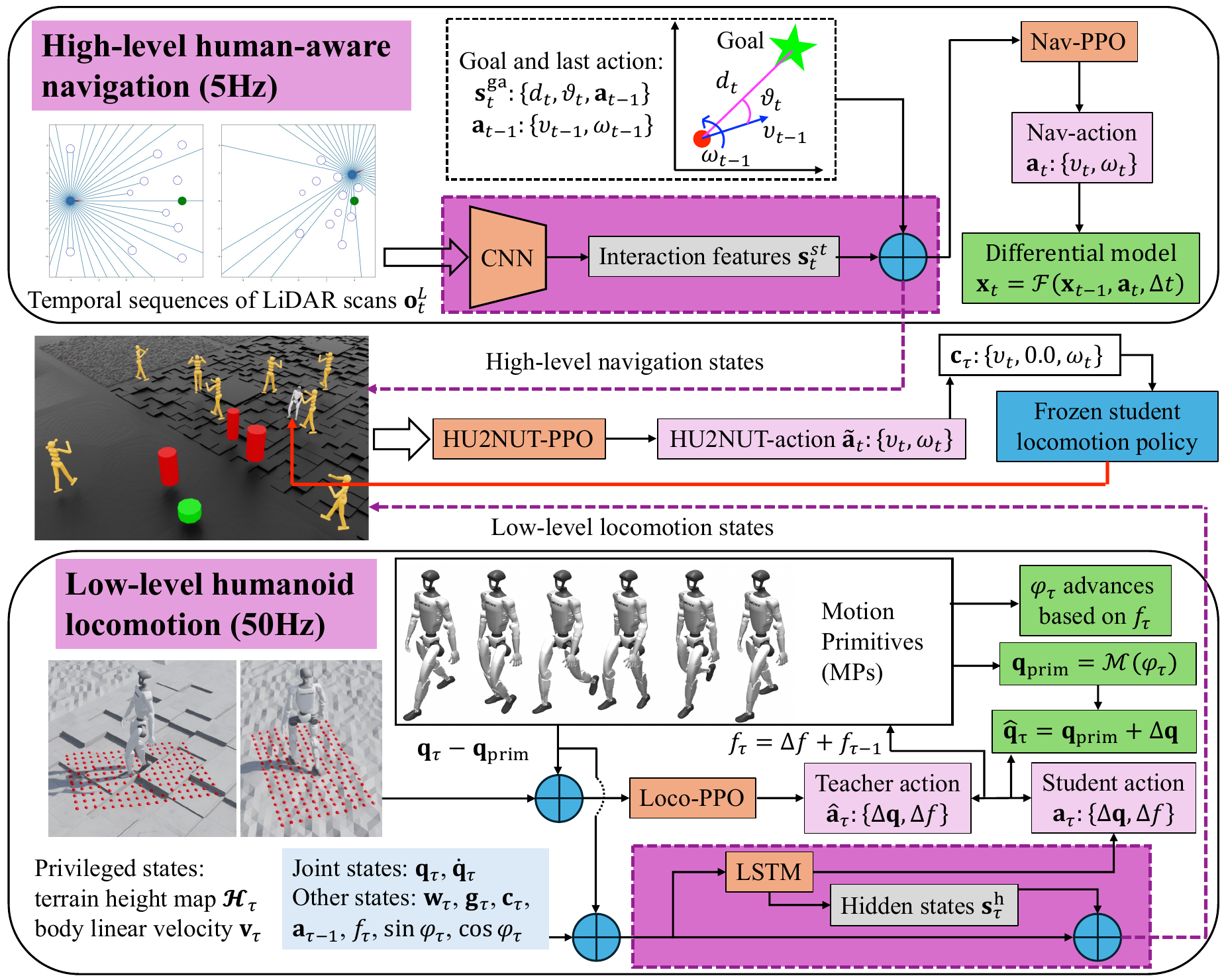}
	\caption{Overall hierarchical framework. In the first stage, the high-level navigation policy is trained decoupled from the low-level controller, for which a privileged teacher is distilled into a deployable student. Unifying the two policies yields \textbf{HU2NUT}.}
	\label{overallFramework}
\end{figure*}

\subsection{Overall Framework} \label{overall_framework_introduction}
Rather than training a monolithic policy, we propose a hierarchical approach that trains two specialized policies concurrently: a low-level locomotion controller that tracks a broad range of linear and angular velocity commands over rough terrain, and a high-level navigation policy that maps temporal sequences of raw LiDAR scans directly to target velocities, so that a simplified differential-drive robot avoids moving crowds and static obstacles while reaching its goal. 

\textit{Remark 1: On the real robot, this planar scan is not the raw sensor stream but a virtual 2D LiDAR interface, reconstructed from a prior map and clustered object detections (Section~\ref{hardware_system}); this deliberate abstraction decouples the policy from the specifics of the 3D sensor and bridges the sim-to-real perception gap, at the cost of requiring a prior map to define corridor walls.}

In the first stage, we train a privileged low-level locomotion teacher policy with omniscient state information, including an explicit terrain height map and the robot's true linear velocity; real human gait references, formulated as motion primitives (MPs), enter both the observation space and the reward function as motion priors, guiding the policy toward natural gaits. For robust sim-to-real transfer, we then distill a student policy that relies only on proprioceptive observations. The high-level navigation policy is developed independently in this stage. In the second stage, we unify locomotion and navigation in a single policy: the navigation policy is extended with the humanoid's proprioceptive states and the implicit terrain features of the student policy, with an explicit fall penalty to enforce stability, and is optimized in human-populated, uneven environments. Fig.~\ref{overallFramework} illustrates the overall architecture.

\textit{Remark 2: Throughout, we target uneven terrain that is proprioceptively traversable: the low-level policy absorbs terrain irregularities that it senses through contact and proprioceptive history, while neither level observes the terrain geometry ahead exteroceptively. This choice keeps the perception stack simple and robust, but planning around untraversable hazards, such as high steps or drop-offs, requires exteroceptive elevation mapping and is outside the scope of this work.}

The two-stage structure is motivated by what each stage can teach and measure. Learning crowd navigation requires millions of interaction episodes; the lightweight 2D simulator provides them at a rate orders of magnitude higher than full-body physics simulation, and, since the two levels share the same $(v, \omega)$ command interface, the planner can be designed and benchmarked there against the navigation literature under identical conditions (Section~\ref{simulation_evaluations_navigation}). What the 2D stage cannot provide is precisely what the second stage adds: the true tracking dynamics of the gait (velocity lag, turning authority, terrain-induced slowdowns) and the fall-avoidance behavior, which only exist on the full-body model. The unified policy of the second stage is therefore trained in the coupled simulation, in which the full-body physics replaces the unicycle while the crowd remains in the lightweight simulator, so the full-body sampling budget is spent only on what the 2D stage cannot teach.

\subsection{Problem Formulation}
The low-level locomotion policy, the high-level navigation policy and the unified extended policy are formulated as POMDPs, each defined by a seven-tuple $\left(S, A, T, R, \Omega, O, \gamma \right)$. $S$ is the state space, e.g., the joint positions and joint angular velocities for the locomotion policy and the relative goal coordinates for the navigation and extended policies. $A$ is the action space: target joint positions for locomotion and continuous velocity commands for navigation. $T(s' | s, a)$ is the state transition probability, represented implicitly by Isaac Sim for locomotion and by an abstracted differential-drive model for navigation. $R(s, a)$ is the immediate scalar reward for executing action $a \in A$ in state $s \in S$. $\Omega$ is the observation space, e.g., privileged terrain height maps and raw LiDAR scans. $O\left(o|s', a \right)$ is the probability of receiving observation $o \in \Omega$ when action $a$ leads to state $s'$. Finally, $\gamma \in [0, 1)$ is the discount factor of future rewards.

For locomotion, we use DRL within a teacher--student distillation paradigm. For the teacher training, we bypass partial observability by formulating the task as a fully observable MDP and train an expert teacher policy with proximal policy optimization (PPO) \cite{schulman2017proximal}, granting it privileged simulation states, such as precise local terrain height maps. In the student distillation process, as these privileged data are unavailable in the real POMDP, we distill the teacher's behavior into a student policy. The student network uses a recurrent architecture to process the history of proprioceptive observations, implicitly reconstructing latent features of the unobserved terrain from onboard sensor streams.

For navigation, PPO optimizes the policy directly within the POMDP formulation. Unlike the multi-stage distillation used for locomotion, the navigation and extended policies take temporal sequences of raw LiDAR scans as input and are trained in a single stage. From this observation history, the policy implicitly infers the temporal dynamics of the surrounding obstacles, including their velocities, accelerations, headings and interactions. This history-conditioned observation mitigates the partial observability and approximately restores the Markov property, so the policy learns reactive obstacle avoidance and goal-directed behavior without privileged simulation states, such as tracked humans and their future trajectories.

\subsection{PPO Preliminaries}
Let $\theta$ denote the parameters of the policy $\pi_{\theta} \left(a_t|s_t,o_t\right)$, where $o_t$ is omitted when the environment is fully observable. The probability ratio between the new policy and the old policy $\pi_{\theta_{\mathrm{old}}}$ is
\begin{equation}
    r_t\left(\theta\right) = \frac{\pi_{\theta} \left(a_t|s_t,o_t\right)}{\pi_{\theta_{\mathrm{old}}} \left(a_t|s_t,o_t\right)}.
    \label{ppoRatio}
\end{equation}
To keep the updated policy close to its predecessor, PPO maximizes the clipped surrogate objective
\begin{equation}
    \begin{split}
        &L^{\mathrm{CLIP}}(\theta) = \\
        &\hat{\mathbb{E}}_t \left[ \min\left(r_t(\theta)\hat{A}_t, \, \text{clip}(r_t(\theta), 1 - \epsilon, 1 + \epsilon)\hat{A}_t\right) \right],
    \end{split}
    \label{surrogateObjective}
\end{equation}
where $\epsilon$ is a hyperparameter that sets the clipping range and $\hat{A}_t$ is the estimated advantage at time step $t$, computed over a finite trajectory window to balance bias and variance:
\begin{equation}
    \begin{split}
        \hat{A}_t &= \sum_{l=0}^{\hat{T}-t-1} (\gamma \lambda)^l \delta_{t+l}^{V}, \\
        \delta_t^V &= r_t + \gamma V_\phi(s_{t+1},o_{t+1}) - V_\phi(s_t,o_t),
    \end{split}
    \label{ppoAdvantage}
\end{equation}
where $\lambda \in (0, 1]$ is the generalized advantage estimation (GAE) parameter, $\delta_t^V$ is the temporal-difference (TD) error, $V_\phi$ is the value function with critic parameters $\phi$, and $\hat{T}$ is the trajectory horizon.

The critic parameters $\phi$ are updated by minimizing the mean squared error (MSE) over the trajectory batch:
\begin{equation}
    L^{\mathrm{VF}}(\phi) = \hat{\mathbb{E}}_t \left[ \left( V_\phi(s_t,o_t) - G_t \right)^2 \right],
    \label{valueLoss}
\end{equation}
where $G_t = \hat{A}_t + V_\phi(s_t,o_t)$ is the bootstrapped return estimate from time step $t$.

To avoid ambiguity between the two levels of the hierarchy, we use distinct temporal indices: $\tau$ for the time steps and variables (observations, states, actions and rewards) of the low-level locomotion policy, and $t$ for those of the high-level navigation policy. For reproducibility, all policy training and testing details will be released with the code.

\section{Human-Gait-Aware Locomotion} \label{humanoid_locomotion}
As illustrated in Fig.~\ref{overallFramework}, the low-level locomotion controller comprises motion primitives (MPs), a PPO-based teacher policy trained on fully observable states, and a student policy that uses long short-term memory (LSTM) layers to implicitly reconstruct the privileged terrain profile and the body linear velocity from proprioceptive history.

\subsection{Motion Primitives}
Our MPs are built from human motion capture data recorded on flat ground at a constant velocity: one complete gait cycle of straight-line walking, and a straight-line running clip of about six gait cycles. The raw joint trajectories are retargeted to the 23 degrees of freedom (DoFs) of the Unitree G1 to account for the morphological differences. To cover a range of locomotion velocities, we temporally scale each reference trajectory, whose nominal speed is $0.9\text{ m/s}$ for walking and $1.6\text{ m/s}$ for running, modulating the gait frequency to obtain a set of target velocities; each resulting reference gait, characterized by its frequency $f$, is a discrete MP. The walk and run policies (HU2NUT-Walk and HU2NUT-Run in Section~\ref{simulation_evaluations_locomotion}) are trained with the walking and running MPs, respectively. Here, \emph{walk} and \emph{run} refer to the gait topology of the reference motion --- the run gait contains a flight phase --- rather than to the deployed speed: both policies track the same command range, and navigation commands are capped at $0.5$ m/s (Section~\ref{human_aware_navigation}). We found that the walking gait is much softer and more energy-efficient, while the running gait shows stronger adaptability to uneven terrain. This finding suggests a terrain-adaptive strategy: the walking gait is suited to flat terrain, whereas the running gait is preferable on uneven surfaces.

For each MP, a generator $\mathcal{M}\left(\varphi_{\tau}\right)$ outputs the reference joint configuration $\mathbf{q}_{\mathrm{prim}} \in \mathbb{R}^{23}$ at each time step from the current gait phase $\varphi_{\tau} \in [0, 2\pi)$. The phase advances with the gait frequency as $\varphi_{\tau} = \left(\varphi_{\tau-1} + 2\pi f_{\tau} \Delta \tau\right) \bmod 2\pi$, where $\Delta \tau$ is the low-level control time step, and the locomotion policy adjusts the frequency at every control step as $f_{\tau} = f_{{\tau}-1} + \Delta f_{\tau}$, where the increment $\Delta f_{\tau}$ is output directly as a continuous component of the policy's action.

\subsection{Locomotion Actions}
The locomotion action $\mathbf{a}_{\tau} \in \mathbb{R}^{24}$ of both the teacher and the student policy concatenates the residual joint positions $\Delta \mathbf{q}_{\tau} \in \mathbb{R}^{23}$ and the frequency increment $\Delta f_{\tau} \in \mathbb{R}$; the target joint positions are $\hat{\mathbf{q}}_{\tau} = \mathbf{q}_{\mathrm{prim}} + \Delta \mathbf{q}_{\tau}$.

\subsection{Observations and States} \label{locomotion_obs}
The observation $\mathbf{o}_{\tau} := \{\mathcal{H}_{\tau}, \mathbf{v}_{\tau}\} \in \mathbb{R}^{190}$ of the teacher policy consists of privileged information available in simulation: a local terrain height map $\mathcal{H}_{\tau} \in \mathbb{R}^{187}$, covering a $1.6\text{ m} \times 1.0\text{ m}$ area at a resolution of $0.1\text{ m}$ (a flattened $17 \times 11$ grid), and the robot's true linear velocity in the body frame $\mathbf{v}_{\tau} \in \mathbb{R}^{3}$.

The teacher and student policies share the same proprioceptive state $\mathbf{s}_{\tau} \in \mathbb{R}^{105}$:
\begin{equation*}
    \mathbf{s}_{\tau} := \{\mathbf{q}_{\tau}, \dot{\mathbf{q}}_{\tau}, \boldsymbol{\omega}_{\tau}, \mathbf{g}_{\tau}, \mathbf{c}_{\tau}, \mathbf{a}_{\tau - 1}, f_{\tau}, \sin{\varphi_{\tau}}, \cos{\varphi_{\tau}}, \tilde{\mathbf{q}}_{\tau}\},
\end{equation*}
where $\mathbf{q}_{\tau}, \dot{\mathbf{q}}_{\tau} \in \mathbb{R}^{23}$ are the measured joint positions and velocities; $\boldsymbol{\omega}_{\tau} \in \mathbb{R}^{3}$ is the base angular velocity; $\mathbf{g}_{\tau} \in \mathbb{R}^{3}$ is the projected gravity vector in the base frame; $\mathbf{c}_{\tau} \in \mathbb{R}^{3}$ is the body-frame velocity command, comprising the forward velocity $v_{\tau}^{x,\mathrm{cmd}} \in [0.0, 1.0]\text{ m/s}$, the lateral velocity, fixed at $0\text{ m/s}$ because the MPs contain only sagittal motion --- single-direction primitives keep the imitation objective well-defined and the learned gait stable, with turning delegated to the yaw command --- and the yaw rate $\omega_{\tau}^{z,\mathrm{cmd}} \in [-1.0, 1.0]\text{ rad/s}$; $\mathbf{a}_{\tau - 1} \in \mathbb{R}^{24}$ is the previous action; and $\tilde{\mathbf{q}}_{\tau} = \mathbf{q}_{\tau} - \mathbf{q}_{\mathrm{prim}}$ is the measured deviation from the MP (distinct from the action component $\Delta \mathbf{q}_{\tau}$).

\subsection{Networks} \label{locomotion_network}
The locomotion policy is trained in two stages. In the first stage, the privileged teacher policy is trained with PPO on both the privileged observations $\mathbf{o}_{\tau}$ and the proprioceptive states $\mathbf{s}_{\tau}$; its actor and critic are multi-layer perceptrons (MLPs) with hidden layers of $[512, 256, 128]$ units and exponential linear unit (ELU) activations. In the second stage, the teacher is frozen \cite{lee2020learning}, and we optimize a student policy consisting of an LSTM layer with a hidden dimension of $256$ followed by an MLP with hidden layers of $[128, 128, 128]$ units and ELU activations. The student is trained to minimize the MSE between the teacher's and the student's actions, which distills the privileged behavior into a policy that uses only the proprioceptive states $\mathbf{s}_{\tau}$. The LSTM hidden state $\mathbf{s}_\tau^h \in \mathbb{R}^{256}$ (Fig.~\ref{overallFramework}) is also added to the observation space of the unified navigation policy (Section~\ref{unified_humanoid_navigation}), giving it temporal context.

\subsection{Rewards}
\renewcommand\arraystretch{1.1}
\begin{table*}[!t]
	\footnotesize
	\centering
	\caption{Reward terms of the teacher policy; $\bar{T}\left(x;c, m\right)$ is the linear tolerance function.}
	\begin{tabular}{c@{\hspace{6pt}} c@{\hspace{6pt}} c@{\hspace{6pt}} c} 
		\hline
		  Reward Name                             & Weight    & Mathematical Expression        & Justification   \\
		\hline 
        Imitation                               & 6     & $r_{\mathrm{imit}}=\bar{T}\left(\sum_{i=1}^{n} {\left|q_{\mathrm{prim},i}-q_{\tau,i}\right|};0,5\right)$      & Encourage similarity to motion primitives   \\
		$\mathbf{v}_{\tau}^{xy,\mathrm{cmd}}$ tracking   & 5     & $r_{\mathrm{lin}}=\bar{T}\left( \Vert \mathbf{v}_{\tau}^{xy,\mathrm{cmd}}-\mathbf{v}_{\tau}^{xy}\Vert;0.05,1.5\right)$      & Encourage accurate planar velocity tracking   \\
        $\omega_{\tau}^{z,\mathrm{cmd}}$ tracking   & 5     & $r_{\mathrm{ang}}=\bar{T}\left( | \omega_{\tau}^{z,\mathrm{cmd}}-\omega_{\tau}^{z}|;0.05,1.0\right)$      & Encourage accurate yaw rate tracking   \\
        Feet air time              & 25     & $r_{\mathrm{air}}=\sum_{i=1}^{2} {\left(t_{\mathrm{air},i}-0.5\right)\delta_{\mathrm{first},i}}$      & Encourage clean footsteps when moving   \\
        Joint torques                & $10^{-5}$     & $r_{\mathrm{torque}}=-\sum_{i=1}^{n}{\mathcal{T}_{\tau,i}^2}$      & Penalize joint torques   \\
        Joint accelerations          & $5\times10^{-8}$     & $r_{\mathrm{acc}}=-\sum_{i=1}^{n}{\ddot{q}_{\tau,i}^2}$      & Penalize joint jitter   \\
        Action rate          & 0.1     & $r_{\mathrm{action}}=-\sum_{i=1}^{n}{\left(a_{\tau, i} - a_{\tau-1, i}\right)^2}$      & Penalize sudden action changes   \\
        Frequency action          & 2.5     & $r_{\mathrm{freq}}=-\left|\Delta f_\tau\right|$      & Penalize gait frequency changes   \\
        Flat orientation          & 2     & $r_{\mathrm{orient}}=-\left[\left(g_\tau^x\right)^2 + \left(g_\tau^y\right)^2\right]$      & Penalize body leaning and wobbling   \\
        $\boldsymbol{\omega}_{\tau}^{xy}$ stability     & 0.1     & $r_{\mathrm{stable}}=-\left[\left(\omega_{\tau}^{x}\right)^2 + \left(\omega_{\tau}^{y}\right)^2\right]$      & Penalize body roll and pitch motions   \\
        Feet impact          & $10^{-4}$     & $r_{\mathrm{impact}}=-\mathrm{clip}\left(f_{\max}^{\mathrm{impact}}-500;0, 400\right)$      & Penalize heavy foot impacts  \\
        Feet slippage          & 0.25     & $r_{\mathrm{slip}}=-\sum_{i=1}^{2} \Vert \mathbf{v}_{i}^{xy, \mathrm{foot}} \Vert \cdot \delta_i$      & Penalize horizontal foot velocity    \\
        Undesired contact          & 3     & $r_{\mathrm{contact}}=-\mathbf{1}_{\exists f_i^{\mathrm{body}}>0.1}$      & Penalize undesired contact   \\
        Feet distance          & 0.25     & $r_{\mathrm{feetdis}}=-\max\{0.3-f_d, 0.0\}$      & Penalize close foot distance   \\
        Feet stumble          & 1     & $r_{\mathrm{stumble}}=-\sum_{i=1}^2{\mathbf{1}_{\Vert \mathbf{F}_{i}^{xy, \mathrm{foot}} \Vert >5F_{i}^{z, \mathrm{foot}}}}$      & Penalize horizontal foot collisions   \\
        Unsafe footholds          & 15     & $r_{\mathrm{edge}}=-\mathbf{1}_{\mathrm{level}>3}\cdot\sum_{i=1}^{2}\Delta \bar{\mathbf{z}}_i\cdot \delta_i$      & Penalize foot placement on terrain edges   \\
        Flight          & 1     & $r_{\mathrm{flight}}=-\mathbf{1}_{\delta _0=0 \wedge \delta _1=0}$      & Penalize simultaneous loss of foot contact   \\
        Heading deviation          & 2     & $r_{\mathrm{heading}}=-\mathbf{1}_{|\alpha_{\mathrm{target}}-\alpha|>0.5}$      & Penalize ignoring target heading   \\
		\hline
	\end{tabular}
	\label{rewardLocomotion}
\end{table*}
To guide the policy toward the desired behaviors, we use the reward terms summarized in Table~\ref{rewardLocomotion}. Some
of them use a linear tolerance function $\bar{T}\left(x;c,m\right)$, which equals 1 while the error $x$ is within a threshold $c$ and decreases linearly to 0 over a margin $m$:
\begin{equation}
    \bar{T}(x; c, m) = \begin{cases} 
        1, & \text{if } |x| \le c \\ 
        1 - \dfrac{|x| - c}{m}, & \text{if } c < |x| \le c + m \\ 
        0, & \text{if } |x| > c + m. 
    \end{cases}
    \label{tolerance}
\end{equation}
The remaining notation in Table~\ref{rewardLocomotion} is as follows: $t_{\mathrm{air},i}$ is the swing duration of foot $i$, and $\delta_{\mathrm{first},i} \in \{0, 1\}$ equals $1$ only at its first touchdown after a swing phase; $\mathcal{T}_{\tau,i}$ is the torque of the $i$-th joint; $g_{\tau}^x$ and $g_{\tau}^y$ are the components of the projected gravity vector; $f_{\max}^{\mathrm{impact}}$ is the peak foot contact force at touchdown; $\mathbf{v}_{i}^{xy, \mathrm{foot}}$ is the horizontal velocity of foot $i$, and $\delta_i \in \{0, 1\}$ indicates its ground contact; $f_i^{\mathrm{body}}$ is the contact force on the $i$-th non-foot link; $f_d$ is the distance between the feet; $\mathbf{F}_i^{xy,\mathrm{foot}}$ and $F_i^{z,\mathrm{foot}}$ are the horizontal and vertical ground reaction forces of foot $i$; $\mathrm{level} > 3$ indicates a terrain curriculum level above 3; $\Delta \bar{\mathbf{z}}_i$ is the mean elevation deviation of the terrain beneath foot $i$; and $\alpha$ and $\alpha_{\mathrm{target}}$ are the actual and target heading angles.

The total reward at time step $\tau$ is the weighted sum of all reward terms, scaled by the control time step: $r_{\tau} = \Delta \tau \sum_{k} w_k r_k$, where $w_k$ is the weight of the reward term $r_k$ in Table~\ref{rewardLocomotion}.

\subsection{Terrain Curriculum and Domain Randomization}
Although the human reference is recorded on flat ground, we procedurally generate three terrain types: random uniform height fields with peak elevations up to $0.05\text{ m}$, discrete blocks with steps up to $0.08\text{ m}$, and slopes with gradients up to $0.2$. An automatic curriculum gradually increases the terrain difficulty during training, ensuring a stable transition from the flat-ground MPs to rough-terrain traversal.

\renewcommand\arraystretch{1.1}
\begin{table}[!t]
	\footnotesize
	\centering
	\caption{Domain randomization for locomotion. Ranges with units are additive; the rest are multiplicative factors.}
	\begin{tabular}{c c c} 
		\hline
		Type  & Domain                      & Noise         \\
		\hline 
        \multirow{4}{*}{Properties}    & Friction coefficient     & [0.8, 1.2]      \\
                                        & Link mass                & [0.8, 1.2] \\
                                        & PD gains                 & [0.8, 1.2] \\
		                                  & Body mass                & [-3.0, 3.0] kg     \\
                                        & $xyz$ CoM                 & [-0.03, 0.03] m     \\
        \hline
        \multirow{6}{*}{Observations} & Body linear velocity $\mathbf{v}_{\tau}$  & [-0.1, 0.1] m/s          \\
                                      & Body angular velocity $\boldsymbol{\omega}_{\tau}$ & [-0.2, 0.2] rad/s        \\
                                      & Projected gravity $\mathbf{g}_{\tau}$          & [-0.05, 0.05]              \\
                                      & Joint position $\mathbf{q}_{\tau}$              & [-0.01, 0.01] rad        \\
                                      & Joint velocity $\dot{\mathbf{q}}_{\tau}$            & [-1.5, 1.5] rad/s        \\
                                      & Height map $\mathcal{H}_{\tau}$                 & [-0.1, 0.1] m            \\
        \hline
        Disturbance                   & $xy$ push velocity             & [-0.707, 0.707] m/s \\
		\hline
	\end{tabular}
	\label{locomotionDomainRandomization}
\end{table}

To bridge the sim-to-real gap, we randomize the robot's dynamic properties, its observations and external disturbances (Table~\ref{locomotionDomainRandomization}), which supports zero-shot real-world deployment.

\section{Human-Interaction-Aware Navigation} \label{human_aware_navigation}
As depicted in Fig.~\ref{overallFramework}, the high-level human-aware navigation policy integrates three modules: a CNN encoder that extracts latent spatial and interaction features from temporal stacks of LiDAR scans, a PPO-based policy that maps these features and explicit robot states to velocity commands, and a simplified differential-drive kinematic model that governs the state transitions. As defined in the introduction, \emph{human-aware} means \emph{human interaction awareness}: from the scan history the policy learns to anticipate pedestrian motion and mutual interactions and to yield or detour early, rather than treating people as static geometry or independent moving objects. 

\subsection{Kinematics and Actions}
We model the ego-agent's motion with a unicycle-type differential-drive kinematic model:
\begin{equation}
        \mathbf{x}_{t+1}=\mathbf{x}_t + \mathbf{B}\left(\psi_t\right) \mathbf{a}_t \Delta t,
    \label{differentialKinematics}
\end{equation}
where $\Delta t$ is the integration time step; $\mathbf{a}_t = [v_t, \omega_t]^{\top} \in \mathbb{R}^2$ is the action, comprising the linear velocity $v_t \in [0, 0.5]$ m/s and the angular velocity $\omega_t \in [-1.0, 1.0]$ rad/s; $\mathbf{x}_t = [x_t, y_t, \psi_t]^{\top} \in \mathbb{R}^3$ is the robot state, i.e., its planar position and yaw; and $\mathbf{B}\left(\psi_t\right) \in \mathbb{R}^{3 \times 2}$ is the input matrix with rows $[\cos{\psi_t}, 0]$, $[\sin{\psi_t}, 0]$ and $[0, 1]$. To ensure dynamic stability and avoid abrupt velocity transients of the humanoid in the real world, the maximum forward velocity is limited to $v_{\max} = 0.5\text{ m/s}$.

\subsection{Observations and States}
Rather than relying on fully observable human states, such as ground-truth positions, velocities and preferred speeds, we use a raw sensory observation $\mathbf{o}_t^L \in \mathbb{R}^{6 \times 1800}$: a temporal sequence of six consecutive LiDAR scans with $1,800$ range measurements each, which implicitly encodes spatio-temporal interaction features and requires no external motion capture, explicit human tracking or motion prediction. In simulation this observation is the simulator's raw scan; on the real robot the same interface is synthesized from clustered object detections and prior-map boundaries (Section~\ref{hardware_system}), so the policy consumes an identical representation in training and deployment. In addition, the state $\mathbf{s}_{t}^{ga}:=\left[d_t, \vartheta_t,\mathbf{a}_{t-1}\right]$ comprises the relative goal position $[d_t, \vartheta_t]^{\top}$ in the ego-centric frame (distance and bearing) and the previous action $\mathbf{a}_{t-1} \in \mathbb{R}^2$, which supports the action-smoothness penalties and conveys the currently executed command for reasoning about human-robot interactions.

\subsection{Networks} \label{network_navigation}
\begin{figure}[!t]
	\centering
	\small
	\includegraphics[width=8.5cm]{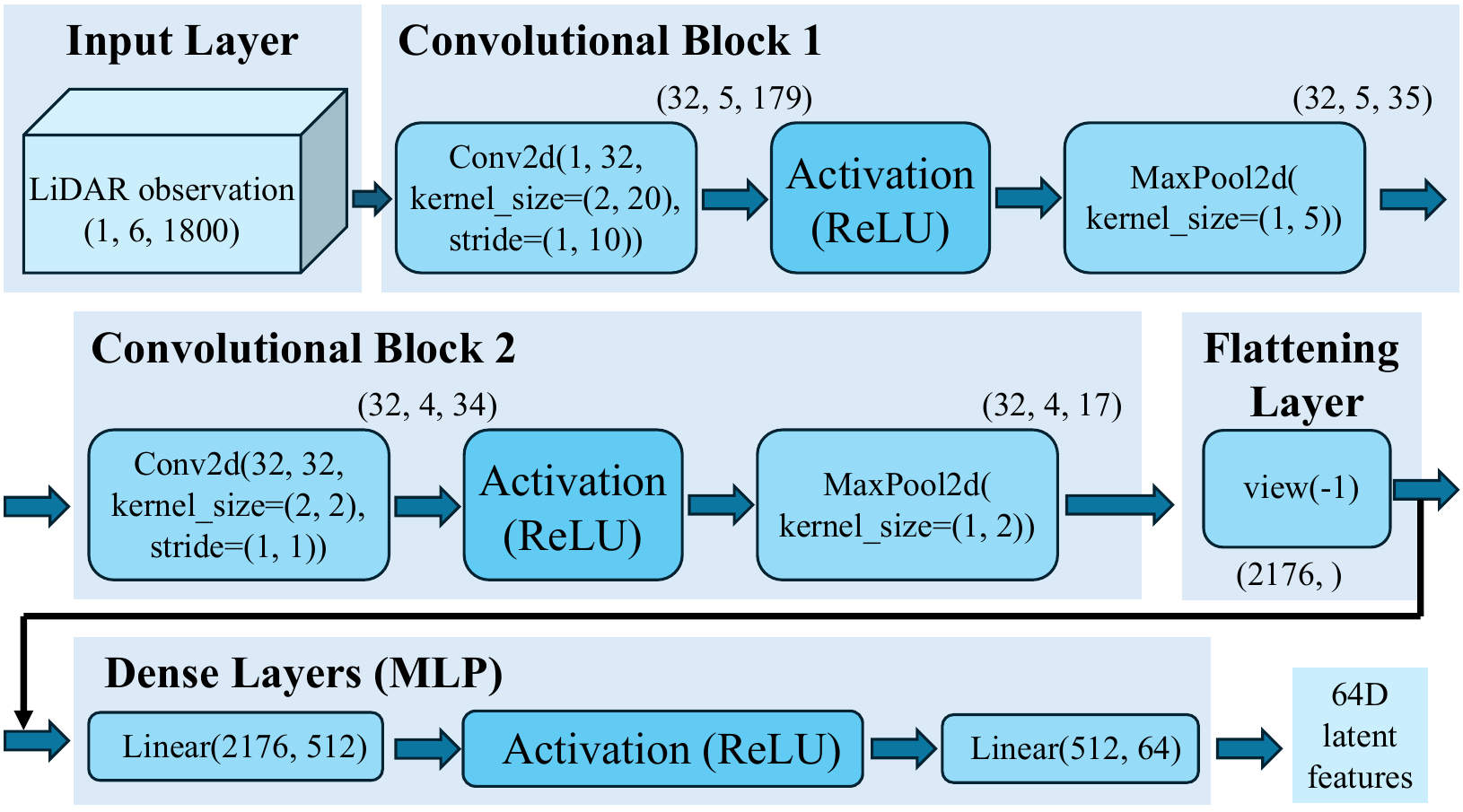}
	\caption{LiDAR encoder: convolutional layers followed by an MLP compress the stacked scans into a low-dimensional embedding.}
	\label{lidarEncoderFigure}
\end{figure}
To extract latent spatio-temporal features $\mathbf{s}_{t}^{st}$ from $\mathbf{o}_t^L$ (Fig.~\ref{overallFramework}), we use the CNN shown in Fig.~\ref{lidarEncoderFigure}: two convolutional layers followed by two fully connected layers, with rectified linear unit (ReLU) activations, project the stacked input scans onto a $64$-dimensional latent vector. The PPO networks are the same as in Section~\ref{locomotion_network}: the actor and the critic are MLPs with hidden layers of $[512, 256, 128]$ units and ELU activations.

\subsection{Rewards}
Our objective comprises collision-free, human-aware navigation in crowded spaces and stable, terrain-adaptive locomotion. The total reward $r_t^{\mathrm{total}} = r_t^n + r_t^l$ combines a navigation reward $r_t^n$ and a locomotion-related reward $r_t^l$. To encourage efficient goal reaching while penalizing collisions and unsafe proximity to obstacles and pedestrians, $r_t^n$ is defined as
\begin{equation} 
    \begin{aligned}
        &r_t^n = -0.025  \\
        &+\begin{cases} 
            20, & \text{if } d_t^g \leq R \\ 
            -20, & \text{if } d_{\min} \leq R \\ 
            0.2 \cdot \log \frac{d_{\min} - R}{d_{\mathrm{danger}}}, &
            \begin{aligned} 
                &\text{if } d_{\min} > R \text{ and} \\ 
                &d_{\min} < R + d_{\mathrm{danger}} 
            \end{aligned} \\ 
            4 \cdot \left(d_{t-1}^g - d_t^g\right), & \text{otherwise}  
        \end{cases}
    \end{aligned}
    \label{rewardNavigationN}
\end{equation}
where $d_t^g$ is the Euclidean distance to the goal at time $t$; $d_{\min}$ is the minimum range of the current LiDAR scan; $R$ is the circumscribed radius of the robot footprint; and $d_{\mathrm{danger}} = 0.5\text{ m}$ is the clearance threshold between the robot's boundary and the surrounding static or dynamic obstacles. Within this danger band, the logarithmic term is negative (clipped below at $-2$), giving a proximity penalty that grows as the clearance shrinks. The constant $-0.025$ is a per-step cost that discourages long trajectories.

To promote balanced and smooth humanoid locomotion during real-world deployment, we penalize abrupt changes of the commands and large yaw rates, which mitigates high-frequency action jitter and yaw oscillations:
\begin{equation}
    \begin{split}
        r_t^l=&-0.05 \cdot \omega_t^2-0.005 \cdot \left[\left(v_t-v_{t-1}\right)/v_{\max}\right]^2 \\
        &- 0.02 \cdot\left[\left(\omega_t-\omega_{t-1}\right)/\omega_{\max}\right]^2,
    \end{split}
    \label{rewardNavigationL}
\end{equation}
where $v_{\max} = 0.5\text{ m/s}$ and $\omega_{\max} = 1.0\text{ rad/s}$ are the maximum linear and angular velocities, respectively.

\subsection{Pedestrian Models}
To enrich the interactions during training and improve zero-shot sim-to-real transfer, we simulate pedestrians with two established multi-agent models introduced in Section~\ref{related_work}, one of which is chosen at random at the start of each training episode: SFM \cite{helbing1995social}, a microscopic model grounded in classical mechanics that drives each pedestrian toward its preferred velocity within a relaxation time while repulsive forces maintain comfortable distances to the other pedestrians and the static obstacles; and ORCA \cite{van2011reciprocal}, which computes decentralized collision-free velocities by solving, for each agent, a two-dimensional linear program for the velocity closest to its preferred one within the intersection of the half-planes of permitted velocities induced by its neighbors.

\section{Human-Aware Humanoid Navigation} \label{unified_humanoid_navigation}
To enable human-aware navigation and rough-terrain traversal at the same time, we extend the navigation policy of Section~\ref{human_aware_navigation} with the implicit and explicit states of the low-level locomotion controller (Section~\ref{humanoid_locomotion}). A fall penalty is also added to the reward \eqref{rewardNavigationL} to enforce stability, so that the unified policy can be trained directly on the simulated Unitree G1 humanoid.

\subsection{Extension of Human-Aware Navigation}
As illustrated in Fig.~\ref{overallFramework}, the extended observation comprises the LiDAR observation $\mathbf{o}_t^L$, the goal and action state $\mathbf{s}_t^{ga}$, the proprioceptive locomotion state $\mathbf{s}_\tau$, and the recurrent hidden state $\mathbf{s}_\tau^h$ of the student locomotion policy. The navigation policy runs with a time step of $\Delta t = 0.2\text{ s}$ and the locomotion controller with $\Delta \tau = 0.02\text{ s}$; we sample $\mathbf{s}_\tau$ and $\mathbf{s}_\tau^h$ only at the navigation time steps, since the recurrent hidden state already encodes the locomotion history. In addition, a penalty of $-20$ is added to \eqref{rewardNavigationL} whenever a non-foot link of the G1 touches the environment or another link, which enforces collision-free traversal and prevents falls.

\subsection{Network Extension and Training}
To process the high-dimensional locomotion state $\mathbf{s}_t^l = \left[\mathbf{s}_\tau, \mathbf{s}_\tau^h\right] \in \mathbb{R}^{105+256}$, the extended policy includes an MLP encoder with hidden layers of $[256, 128]$ units that compresses it into a $64$-dimensional feature vector $\mathbf{s}_t^{lf}$. The PPO networks are the same as in Section~\ref{network_navigation}, except that the input dimension of the actor and the critic grows by $64$ to accommodate $\mathbf{s}_t^{lf}$.

The extended policy is optimized directly in the coupled simulation and learned from scratch, with the frozen locomotion student tracking its commands throughout training. The standalone navigation policy of Section~\ref{human_aware_navigation} serves as the high-throughput design and benchmarking stage and, composed zero-shot with the locomotion students, as the decoupled baseline of Section~\ref{unified_evaluation}.

\section{Simulation Evaluation of Locomotion} \label{simulation_evaluations_locomotion}
This section evaluates the command tracking and energy efficiency of our locomotion policy in simulation against three imitation-based and three pure-RL baselines.

\subsection{Baselines and Evaluation Metrics}
We compare against three imitation-based baselines: \textbf{SONIC} \cite{luo2026sonic}, a generalist whole-body controller obtained by scaling up humanoid motion tracking, of which we use only the walking-based velocity tracking; \textbf{AMP} \cite{peng2021amp}, which scores motion realism with an adversarial discriminator against unstructured motion data and is combined with PPO in Isaac Sim for the velocity-tracking task; and \textbf{AMO} \cite{li2025amo}, which combines trajectory optimization with sim-to-real RL for whole-body control, of which only the velocity tracking is evaluated. We further compare against three pure-RL baselines: \textbf{PureRL-Ref-Free}, an ablation of our pipeline trained without the motion references of Section~\ref{humanoid_locomotion} and the corresponding reward terms; \textbf{PureRL-UnitreeLab}, Unitree's official open-source velocity-tracking controller\footnote{\url{https://github.com/unitreerobotics/unitree_rl_lab}}; and \textbf{PureRL-IsaacLab}, the default G1 rough-terrain environment of Isaac Lab\footnote{\url{https://github.com/isaac-sim/IsaacLab}}.

Although our references contain only straight walking and running, the locomotion controller still learns to track angular velocities through imitation-based DRL. To assess the controllability of forward and yaw velocities, we use the mean absolute tracking errors $\Delta v_x$ and $\Delta\omega_z$. Pure RL can also track velocities accurately, but its gaits deviate further from the human gait references; since human gaits are generally energy-efficient, we also report the cost of transport (CoT), the energy required to move the robot over a given distance:
\begin{equation}
    \text{CoT} = \frac{\sum_{\tau=1}^{T_c} \sum_{i=1}^{n} |\mathcal{T}_{\tau,i} \dot{q}_{\tau,i}|}{M g \sum_{\tau=1}^{T_c} |v_{x,\text{CoM},\tau}|},
    \label{CoT}
\end{equation}
where $M$ is the robot mass, $g$ is the gravitational acceleration, and $T_c$ is the number of time steps. A lower CoT indicates higher energy efficiency.

The evaluation settings are as follows.
\begin{itemize}
    \item 32 robots are simulated in parallel in Isaac Lab and evaluated simultaneously under identical conditions.
    \item Flat ground: the terrain generator is replaced with a plane, so all results in this section are obtained on flat ground.
    \item Robots: our policies and PureRL-Ref-Free use the standard 23-DoF G1 ($M = 32.11$ kg), as on the real platform. PureRL-IsaacLab uses the default Isaac Lab \texttt{g1\_minimal} asset (37 joints including the hand joints, $M = 32.24$ kg). SONIC, AMP and AMO keep the 29-DoF G1 model ($M = 34.39$ kg) and PureRL-UnitreeLab its own default 29-DoF G1 asset ($M = 33.34$ kg), each with their original settings, for faithful reproduction.
    \item The CoT is evaluated on 10 straight-walking commands, $(v_x, \omega_z) = (0.1,0), (0.2,0), \ldots, (1.0,0)$ (m/s, rad/s). Velocity tracking is evaluated on 22 segments: standing, 5 straight speeds, 4 turns in place and 12 combinations of walking and turning.
    \item Each command is held for 5 s (250 policy steps at 50 Hz) and written to the policy's command input every 10 policy steps ($0.2$ s), matching the period of the navigation layer (Section~\ref{human_aware_navigation}).
\end{itemize}

\subsection{Tracking Performance and Energy Efficiency}

\renewcommand\arraystretch{1.1}
\begin{table}[t]
  \footnotesize
  \centering
  \caption{Command tracking and CoT on flat ground. PureRL-IsaacLab is the demonstration velocity-tracking controller of Isaac Lab, whose performance serves as an upper bound.}
  \label{tracking_cot}
  \begin{tabular}{lccc}
    \toprule
    Method & $\Delta v_x$ [m/s] $\downarrow$ & $\Delta\omega_z$ [rad/s] $\downarrow$ & CoT $\downarrow$ \\
    \midrule
    SONIC \cite{luo2026sonic} & 0.081\,$\pm$\,0.066            & 0.168\,$\pm$\,0.165          & 0.403          \\
    AMP \cite{peng2021amp}    & 0.122\,$\pm$\,0.099            & 0.332\,$\pm$\,0.279          & 0.539          \\
    AMO \cite{li2025amo}      & 0.220\,$\pm$\,0.193            & 0.450\,$\pm$\,0.284          & 0.815          \\
    PureRL-Ref-Free           & 0.325\,$\pm$\,0.284            & 0.283\,$\pm$\,0.333          & 2.052          \\
    PureRL-UnitreeLab         & \textbf{0.035\,$\pm$\,0.033}   & 0.321\,$\pm$\,0.272          & 0.460          \\
    PureRL-IsaacLab           & 0.050\,$\pm$\,0.036            & \textbf{0.084\,$\pm$\,0.071}          & 0.977          \\
    \midrule
    HU2NUT-Walk (ours)               & 0.079\,$\pm$\,0.072           & 0.092\,$\pm$\,0.111  & \textbf{0.389} \\
    HU2NUT-Run (ours)                & 0.050\,$\pm$\,0.044           & 0.104\,$\pm$\,0.120           & 0.596          \\
    \bottomrule
  \end{tabular}
\end{table}

\begin{figure*}[t]
    \centering
    \subfloat[Velocity-tracking error $|\Delta v_x|$.\label{fig:sweep_dvx}]{%
        \includegraphics[width=0.32\textwidth]{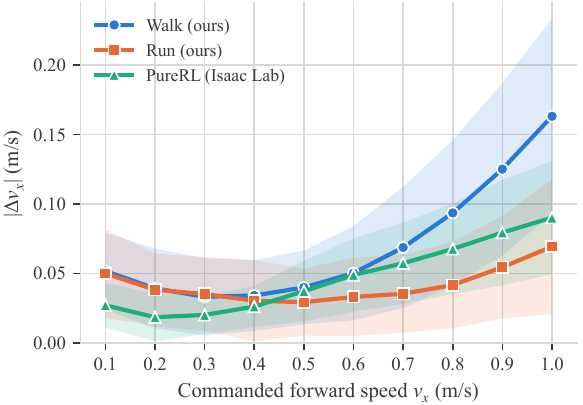}}
    \hfil
    \subfloat[Yaw-rate error $|\Delta \omega_z|$.\label{fig:sweep_dwz}]{%
        \includegraphics[width=0.32\textwidth]{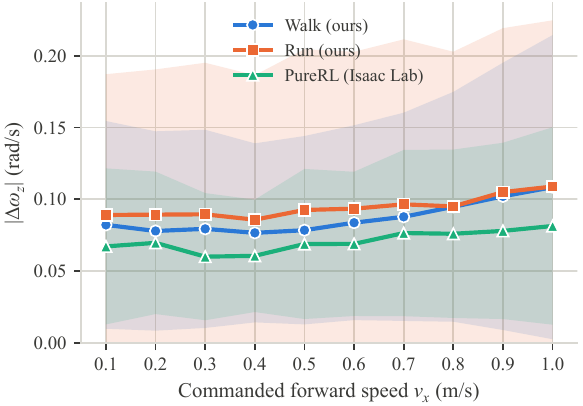}}
    \hfil
    \subfloat[Cost of transport.\label{fig:sweep_cot}]{%
        \includegraphics[width=0.32\textwidth]{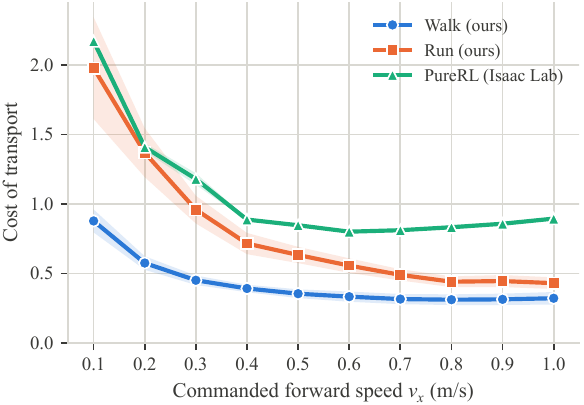}}
    \caption{Straight walking of our walk and run policies versus the pure-RL baseline at $v_x = 0.1$--$1.0$\,m/s on flat ground; shaded bands: $\pm 1$ standard deviation.}
    \label{speed_sweep}
\end{figure*}

Table~\ref{tracking_cot} and Fig.~\ref{speed_sweep} summarize the results.

\textbf{Tracking accuracy.} Our two policies lie on the accuracy--efficiency Pareto front. The run policy attains the best-balanced tracking ($\Delta v_x = 0.050$ m/s, $\Delta \omega_z = 0.104$ rad/s), and the walk policy matches SONIC in forward tracking (0.079 vs.\ 0.081 m/s) while halving its yaw error (0.092 vs.\ 0.168 rad/s). AMP and AMO track less accurately on both axes.

\textbf{Yaw authority.} The aggregate $\Delta v_x$ conceals the capability that a navigation layer relies on most: yaw-rate tracking. PureRL-UnitreeLab achieves the best forward tracking of all methods ($0.035$ m/s) yet barely responds to turn-in-place commands ($\Delta \omega_z = 0.618$ rad/s in this category). AMO's released controller likewise barely turns in place ($\Delta \omega_z = 0.750$ rad/s). In contrast, our policies keep $\Delta \omega_z \approx 0.09$--$0.11$ rad/s in all command categories, covering the range $|\omega_z| \leq 1.0$ rad/s that the navigation policy requires.

\textbf{Energy efficiency.} The three pure-RL variants fail in three distinct ways. PureRL-Ref-Free fails outright: its velocity saturates near 0.47 m/s at the 1.0 m/s command, with a CoT of 2.05 even on its own training terrain, which rules out a flat-ground artifact. PureRL-UnitreeLab trades yaw authority for forward accuracy, as noted above. PureRL-IsaacLab is the strongest pure-RL baseline, with competitive tracking, but at $2.5\times$ the energy of our walk policy (CoT 0.977 vs.\ 0.389; 181 W vs.\ 69 W while moving); Fig.~\ref{speed_sweep} shows that its CoT remains at least $2.4\times$ ours over the navigation-relevant range of 0.3--0.6 m/s. All motion-prior methods (SONIC, AMP and ours) lie in a CoT band of 0.39--0.60, indicating that the motion reference mainly buys an efficient gait at equal accuracy rather than accuracy itself. PureRL-IsaacLab shows that a stock recipe can walk competitively, but locomotion quality alone does not guarantee navigation performance, as analyzed further in Section~\ref{simulation_evaluations_unify}.

\section{Simulation Evaluation of Navigation} \label{simulation_evaluations_navigation}
To demonstrate the effectiveness, generalizability and platform independence of our navigation policy, we re-implement and benchmark $11$ state-of-the-art baselines, both learning-based and classical. We also conduct ablation studies to isolate the contributions of the core architectural components.

\subsection{Environmental Settings and Evaluation Metrics} \label{simulation_nav_env_setting}
\begin{figure}[!t]
	\centering
	\small
	\includegraphics[width=7.5cm]{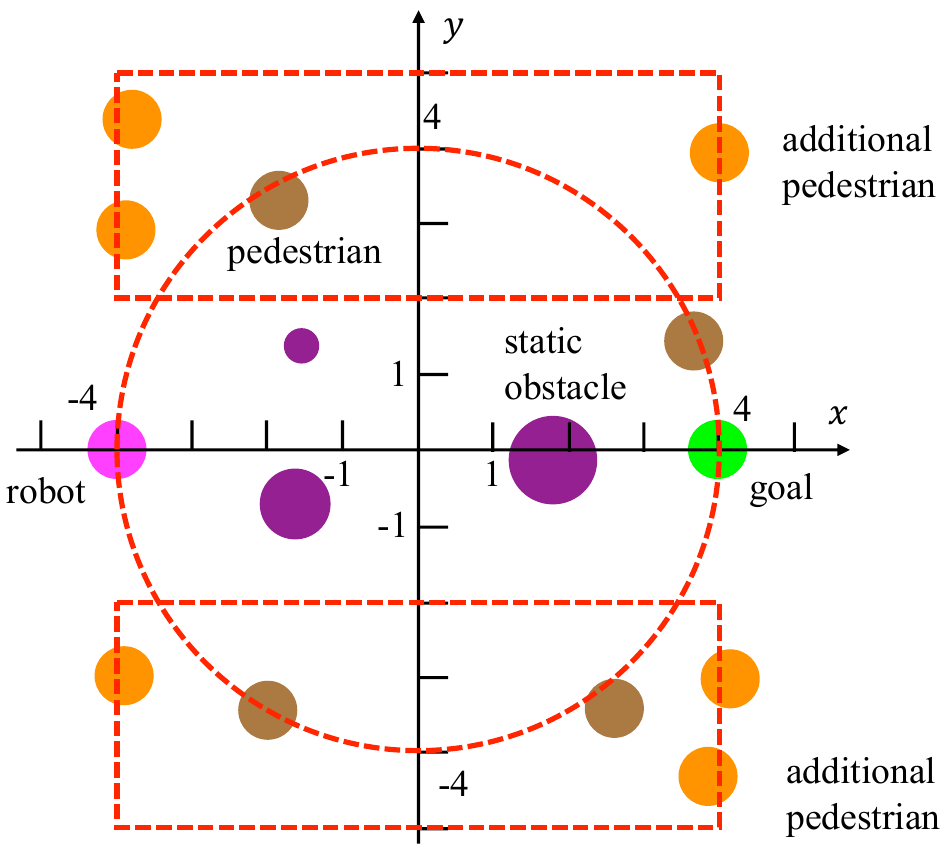}
	\caption{Simulated navigation scenario. The robot (magenta, radius $R = 0.3$\,m) navigates from $(-4, 0)$\,m to the goal (green); static obstacles purple, training pedestrians brown, unseen generalization pedestrians yellow.}
	\label{environmentalSettings}
\end{figure}
Fig.~\ref{environmentalSettings} illustrates the simulation environment. In each episode, the ego-robot starts at $(-4\text{ m}, 0\text{ m}, 0\text{ rad})$ with its goal at $(4\text{ m}, 0\text{ m})$, and has at most $50\text{ s}$ with a control time step of $\Delta t = 0.2\text{ s}$. The environments are randomized, with $1$ to $3$ static obstacles of radii between $0.2$ and $0.4\text{ m}$ and $1$ to $4$ in-distribution training pedestrians of radius $0.3\text{ m}$, which start on a circle of $4\text{ m}$ radius with diametrically opposite goals and walk back and forth. To evaluate zero-shot out-of-distribution generalization, up to six additional, unseen pedestrians are added, moving within the rectangular regions highlighted in Fig.~\ref{environmentalSettings}. Pedestrians move omnidirectionally at up to $1.0\text{ m/s}$, twice the ego-agent's maximum speed, which makes them considerably more agile than the non-holonomic ego-agent.

Each navigation framework is evaluated in $500$ independent trials with randomly initialized environments. All simulations, training and baseline evaluations were run on a workstation with an Intel Core Ultra 7 265K CPU and an NVIDIA GeForce RTX 5080 GPU. We use the following metrics.
\begin{itemize}
    \item \textbf{Success rate ($\text{SR}$, \%):} the percentage of episodes in which the agent reaches the goal without any collision with static or dynamic obstacles.
    \item \textbf{Collision rate ($\text{CR}$, \%):} the percentage of episodes terminated by a collision with an obstacle or a pedestrian.
    \item \textbf{Timeout rate ($\text{TR}$, \%):} the percentage of episodes in which the agent does not reach the goal within $50\text{ s}$.
    \item \textbf{Navigation time ($\text{NT}$, s):} the mean time to the goal over the successful episodes.
    \item \textbf{Inference time ($\text{IT}$, ms):} the computation time of one forward pass that computes an action from the current observations and states.
\end{itemize}

\subsection{Benchmarks}
We compare our framework with baselines from three paradigms: (i) reactive collision avoidance: DWA \cite{fox2002dynamic}, ORCA \cite{van2011reciprocal} and AVOCADO \cite{martinez2025avocado}, an opinion-driven adaptive extension of ORCA; (ii) model-based navigation: a standard nonlinear MPC (N-MPC), T-MPC \cite{de2024topology}, SICNav \cite{samavi2025safe} and NeuPAN \cite{han2025direct}; and (iii) DRL pipelines: DSRNN \cite{liu2021decentralized}, HEIGHT \cite{liu2025height}, DRL-VO \cite{xie2023drl} and LNDNL \cite{zhu2024learn}, described in Section~\ref{related_work}. Table~\ref{tableNavigationComparison} summarizes the results.

\renewcommand\arraystretch{1.1}
\begin{table}[!t]
	\footnotesize
	\centering
	\caption{Navigation benchmark results over 500 random trials.}
	\begin{tabular}{c c c c c c} 
		\hline
		Method         & $\text{SR}$ $\uparrow$      & $\text{CR}$ $\downarrow$     & $\text{TR}$ $\downarrow$    & $\text{NT}$ $\downarrow$   & $\text{IT}$ $\downarrow$\\
		\hline 
	DWA            & 95.0            & 0.8            & 4.2           & 19.41$\pm$3.97 & 2.4\\
        ORCA           & 90.8            & 0.2            & 9.0           & 21.64$\pm$6.85 & \textbf{0.01}\\
	AVOCADO        & 73.6            & 16.0           & 10.4           & 19.07$\pm$4.71 & 0.05\\
        N-MPC          & 22.8            & 5.4            & 71.8           & 21.56$\pm$5.32 & 44.3\\
        T-MPC          & 43.2            & 24.4           & 32.4           & 18.29$\pm$5.15 & 33.2\\
        SICNav         & 57.6            & \textbf{0.0}   & 42.4           & \textbf{17.16}$\pm$2.70 & 78.6\\
        NeuPAN         & 50.0            & 8.0            & 42.0           & 20.35$\pm$5.80 & 127\\
        DSRNN          & 92.8            & 5.4            & 1.8           & 18.73$\pm$2.21 & 0.9\\
        HEIGHT         & 74.8            & 25.2           & \textbf{0.0}  & 20.93$\pm$2.61 & 1.0\\
        DRL-VO         & 83.4            & 16.6           & \textbf{0.0}  & 18.73$\pm$1.19 & 0.6\\
        LNDNL          & 73.2            & 26.8           & \textbf{0.0}  & 19.77$\pm$1.89 & 0.4\\
        \hline 
	\textbf{HU2NUT}-Nav  & \textbf{99.4}  & 0.6           & \textbf{0.0}           & 19.54$\pm$3.09 &0.2\\
		\hline
	\end{tabular}
	\label{tableNavigationComparison}
\end{table}

Our approach achieves the highest $\text{SR}$ with a zero $\text{TR}$, confirming its effectiveness under non-holonomic kinematic constraints. Its inference time of $0.2\text{ ms}$ is beaten only by the analytical ORCA and AVOCADO, and its navigation time is competitive with the DRL-based and reactive approaches, so the higher safety does not come at the expense of time to goal. 

In contrast, MPC-based methods incur computational latencies that hinder real-time deployment and produce overly conservative trajectories. All baselines are evaluated with the same robot footprint and velocity limits on the same workstation, and the external methods use their authors' public implementations; for the three published MPC baselines we additionally performed dedicated per-method adaptation to our $0.5$ m/s differential-drive setup and report the best configuration found. For NeuPAN this included retraining its DUNE point-to-distance network for our workspace scale, constraining its optimization to forward motion, and sweeping its adjustable cost parameters; for T-MPC, replaying the same 500 scenarios in its authors' C++ stack (with constant-velocity pedestrian playback) and sweeping its tracking and goal weights; for SICNav, sweeping its MPC and ORCA-constraint horizons. Even so, the model-predictive planners plateau at $43$--$58\%$ success: SICNav never collides but freezes in $42\%$ of trials, T-MPC trades its freezing for collisions, and NeuPAN sits in between, which indicates that the conservatism and local minima are structural rather than artifacts of poor tuning. 

Reciprocal collision avoidance algorithms (ORCA, AVOCADO) assume holonomic, omnidirectional motion, and their $\text{SR}$ degrades when the robot is limited to $0.5\text{ m/s}$: reactive methods based on reciprocity break down when the ego-agent is less agile than the surrounding humans. DWA achieves a competitive $\text{SR}$, but its search-based formulation incurs a higher $\text{IT}$ that scales poorly with the command space. Finally, the other DRL-based pipelines produce less conservative trajectories but suffer from higher collision rates due to unconstrained policy execution.

\subsection{Ablations}
\renewcommand\arraystretch{1.1}
\begin{table}[!t]
	\footnotesize
	\centering
	\caption{Navigation ablations in terms of the number of LiDAR scans and the encoder structure over 500 random trials.}
	\begin{tabular}{c c c c c} 
		\hline
		Method         & $\text{SR}$ $\uparrow$     & $\text{CR}$ $\downarrow$     & $\text{TR}$ $\downarrow$    & $\text{NT}$ $\downarrow$  \\
		\hline 
            LiDAR-1        & 95.6            & 2.0            & 2.4           & 24.06$\pm$3.63 \\
            LiDAR-4        & 98.4            & 1.6            & 0.0           & \textbf{19.08}$\pm$2.51 \\
		LiDAR-MLP      & 0.0            & 6.0            & 94.0           & - \\
        \hline 
		\textbf{HU2NUT}-Nav  & \textbf{99.4}   & \textbf{0.6}   & \textbf{0.0}           & 19.54$\pm$3.09\\
		\hline
	\end{tabular}
	\label{tableNavigationAblation}
\end{table}
We first vary the number of stacked LiDAR scans from the default six to four and one (LiDAR-4, LiDAR-1); longer histories were not evaluated, as a deeper stack increases the computational cost while the default already reaches $\text{SR} = 99.4\%$. To evaluate the CNN encoder (Fig.~\ref{lidarEncoderFigure}), a LiDAR-MLP baseline replaces it with an MLP with hidden layers of $[512, 256, 128]$ units; LiDAR-1 uses the same MLP, since a single scan does not call for 2D convolutions across stacked frames.

Table~\ref{tableNavigationAblation} summarizes the results. The MLP encoder fails outright: the ego-agent hesitates, oscillating and rotating in place, which results in a high timeout rate. A single scan increases $\text{NT}$ and lowers $\text{SR}$ because the missing temporal history forces conservative stops when dynamic obstacles approach, while reducing the stack to four scans causes only a minor drop yet slightly improves navigation efficiency. Even with fewer stacked scans, the CNN encoder maintains a high $\text{SR}$, in stark contrast to the zero $\text{SR}$ of LiDAR-MLP, which underscores its capacity for spatial feature extraction.

\subsection{Zero-Shot Generalization to Unseen Environments}

\begin{figure*}[!t]
      \centering
      \includegraphics[width=0.88\textwidth]{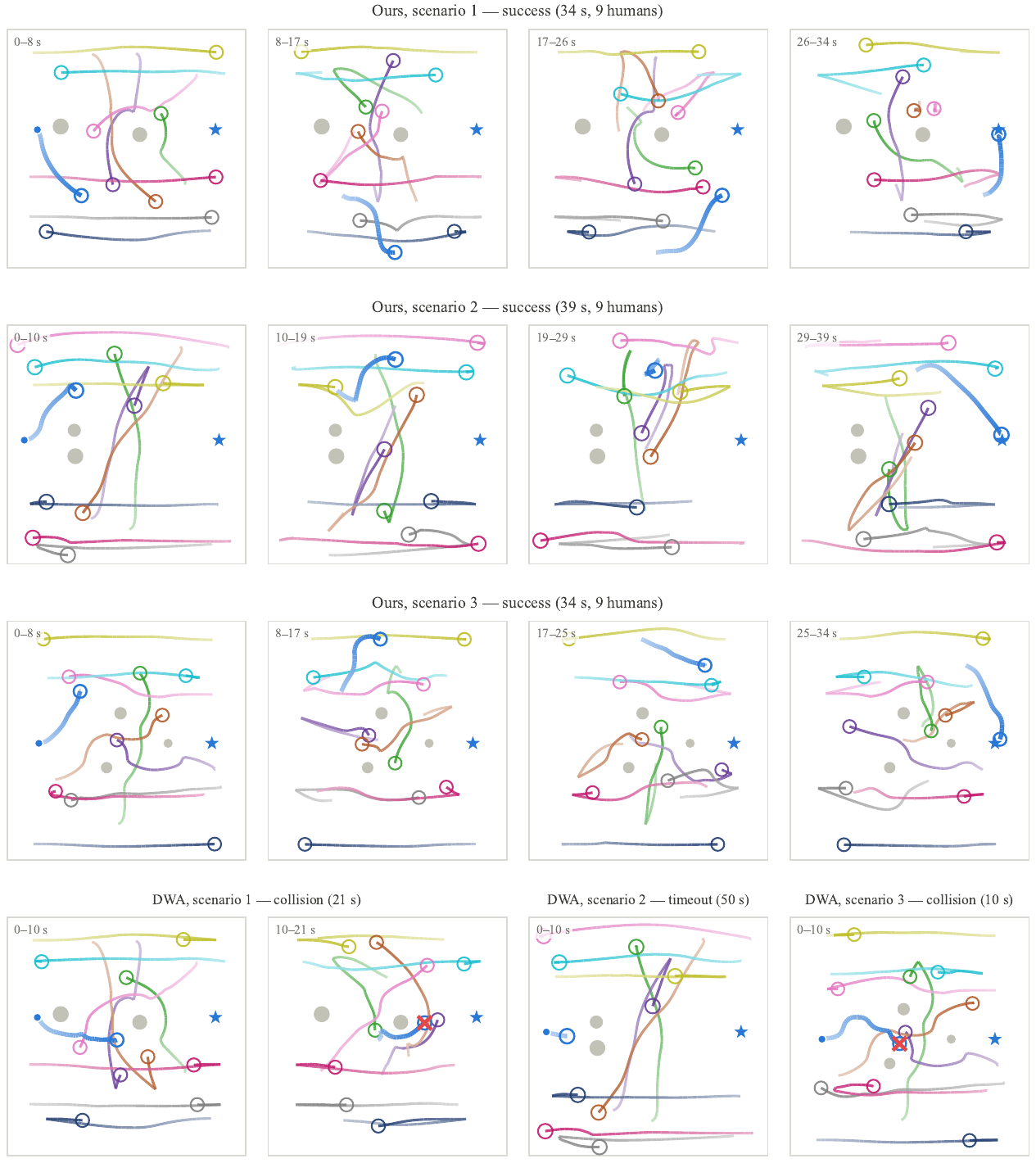}
      \caption{Qualitative comparison across three unseen crowded scenarios with identical initial conditions for both planners. Markers indicate the robot (blue hollow circle), humans (colored hollow circles), static obstacles (two or three filled gray circles), the robot's start position (blue dot) and goal (blue star), and collisions (red cross). Rows~1--3 depict our policy divided into four equal time segments, whereas Row~4 shows DWA (in Scenario~2, only the first $10$\,s prior to timeout are shown, as the robot freezes). Trajectories darken over time, with circles marking the final footprints.}
      \label{generalization_snapshots} 
  \end{figure*}

To evaluate zero-shot generalization to unseen scenarios, we add up to six dynamic humans, as illustrated in Fig.~\ref{environmentalSettings}. Despite the additional clutter, the success rate drops by only $2.2$ percentage points, from $99.4\%$ to $97.2\%$ (Table~\ref{tableNavigationGeneralization}). Compared with DWA, which assumes full observability, our approach achieves a higher success rate ($97.2\%$ vs.\ $94.2\%$) while being less conservative, as its zero timeout rate shows.

Fig.~\ref{generalization_snapshots} illustrates the behavioral difference in three crowded scenarios (nine humans each) under identical initial conditions. Our policy commits to a global detour within the first segment and then follows the crowd's motion with small, smooth corrections until it reaches the goal. DWA instead descends its one-step cost directly toward the goal, which draws it into the densest region, where its constant-velocity prediction breaks down: it collides in the middle of the crowd in scenarios~1 and~3, and in scenario~2 the crossing flow rules out every admissible velocity, leaving the robot frozen near its start until the timeout. Beyond the zero-shot evaluation, retraining the policy in the new environment raises the SR to $98.6\%$ and shortens the navigation time by $14.5\%$ to $18.76$ s, below that of DWA ($18.99$ s), which indicates that our learning pipeline extends readily to more complex interaction environments.

\renewcommand\arraystretch{1.1}
\begin{table}[!t]
	\footnotesize
	\centering
	\caption{Navigation generalization to unexplored and more complex environments over 500 random trials.}
	\begin{tabular}{c c c c c} 
		\hline
		Method           & $\text{SR}$ $\uparrow$     & $\text{CR}$ $\downarrow$            & $\text{TR}$ $\downarrow$   & $\text{NT}$ $\downarrow$  \\
		\hline 
            DWA              & 94.2            & 2.0            & 3.8           & 18.99$\pm$3.08 \\
		\textbf{HU2NUT}-Nav  & 97.2   & 2.8                     & \textbf{0.0}  & 21.94$\pm$5.54\\
            \textbf{HU2NUT}-Nav-Retrain  & \textbf{98.6}   & \textbf{1.4}                     & \textbf{0.0}  & \textbf{18.76}$\pm$2.58\\
		\hline
	\end{tabular}
	\label{tableNavigationGeneralization}
\end{table}

\section{Simulation Evaluation of the Unified Policy} \label{simulation_evaluations_unify}

\subsection{Evaluations} \label{unified_evaluation}

\renewcommand\arraystretch{1.1}
\begin{table*}[!t]
	\footnotesize
	\centering
	\caption{Evaluation of the unified policies and baselines ($3$ seeds $\times$ $500$ random trials).}
	\begin{tabular}{c c c c c c c c}
		\hline
		Method                   & $\text{SR}$ $\uparrow$  & $\text{FR}$ $\downarrow$     & $\text{CR}$  $\downarrow$           & $\text{TR}$ $\downarrow$    & $\text{NT}$ $\downarrow$  & FF $\downarrow$ & $\text{DF}$ $\downarrow$\\
		\hline
            \textbf{HU2NUT-R}        & \textbf{97.3}$\pm$0.3   & \textbf{0.00}    & \textbf{2.5}$\pm$0.3             & 0.13$\pm$0.12           & 19.92$\pm$3.85 & 2.76 & \textbf{2.55}$\pm$4.63 \\
            \textbf{HU2NUT-W}        & 97.0$\pm$0.7      & 0.33$\pm$0.31    & 3.0$\pm$0.7             & \textbf{0.00}                    & 21.65$\pm$4.17 & 2.01 & 2.62$\pm$4.32\\
            run-nostate              & 95.7$\pm$0.9   & 0.07$\pm$0.12    & 4.0$\pm$0.9             & 0.33$\pm$0.12           & 21.19$\pm$4.12 & 2.77 & 2.85$\pm$5.11\\
            walk-nostate             & 95.5$\pm$0.6   & 0.53$\pm$0.23    & 4.5$\pm$0.8             & 0.07$\pm$0.12           & 22.73$\pm$3.53 & 2.00 & 2.68$\pm$5.18\\
            run-decouple             & 95.7$\pm$0.8   & 0.13$\pm$0.23    & 4.0$\pm$0.7             & 0.33$\pm$0.23           & 19.65$\pm$3.53 & 2.76 & 3.40$\pm$5.94\\
            walk-decouple            & 94.7$\pm$1.8   & 0.33$\pm$0.31    & 5.1$\pm$1.8             & 0.13$\pm$0.12           & 20.71$\pm$3.54 & 2.00 & 3.44$\pm$5.80\\
            DSRNN-decouple           & 81.6$\pm$0.7   & \textbf{0.00}    & 12.1$\pm$0.7            & 6.3$\pm$0.1             & 19.62$\pm$4.70 & 2.78 & 4.54$\pm$7.44\\
            DWA-run                  & 90.2$\pm$2.7   & 0.33$\pm$0.42    & 8.9$\pm$2.3             & 0.87$\pm$0.46           & \textbf{19.39}$\pm$3.78 & 2.82 & 4.82$\pm$7.08\\
            DWA-walk                 & 89.5$\pm$0.9   & 0.60$\pm$0.35    & 9.0$\pm$0.6             & 1.47$\pm$0.31           & 20.68$\pm$3.47 & 2.09 & 4.52$\pm$6.27\\
            DWA-PureRL               & 91.4$\pm$1.4   & 0.53$\pm$0.42    & 6.7$\pm$1.0             & 1.93$\pm$0.50           & 20.91$\pm$3.47 & 1.97 & 3.86$\pm$6.02 \\
            HU2NUT-Nav-PureRL        & 95.8$\pm$0.5   & 0.27$\pm$0.31    & 3.9$\pm$0.6             & 0.27$\pm$0.12           & 21.36$\pm$3.64 & \textbf{1.94} & 2.99$\pm$5.57 \\
		\hline
	\end{tabular}
	\label{tableAblationUnified}
\end{table*}

Because PureRL-IsaacLab is the strongest pure-RL locomotion baseline (Section~\ref{simulation_evaluations_locomotion}), and DWA and DSRNN are the top-performing non-learning and learning-based navigation baselines (Section~\ref{simulation_evaluations_navigation}), respectively, we construct the following baselines around them to evaluate our unified navigation policy.
\begin{itemize}
      \item \textbf{HU2NUT-R / HU2NUT-W}: our unified policies. The navigation policy is trained in the loop on top of the frozen run (R) or walk (W) locomotion student in physics simulation, so it experiences the true tracking dynamics of the gait during training.
      \item \textbf{run-decouple / walk-decouple}: the decoupled ablation of HU2NUT. The same navigation architecture, without the humanoid-state inputs, is trained only in the 2D crowd simulator with an ideal unicycle robot and composed zero-shot with the frozen run or walk locomotion student at deployment.
      \item \textbf{run-nostate / walk-nostate}: the input ablation of HU2NUT. The same navigation architecture as the decoupled planners, still without the humanoid-state inputs, is trained in the coupled physics simulation on top of the same frozen run or walk student. It experiences the true gait dynamics during training but cannot observe the locomotion state, separating the effect of integrating the low-level states.
      \item \textbf{DWA-run / DWA-walk}: a classical planning baseline. DWA samples a velocity grid ($v\!\in\![0,0.5]$\,m/s, $\omega\!\in\![-1,1]$\,rad/s), and our run or walk locomotion student tracks its commands.
      \item \textbf{DWA-PureRL}: the same DWA planner paired with a reference-free locomotion controller trained with the Isaac Lab G1 rough-terrain velocity-tracking recipe (pure RL, no motion priors), representing an off-the-shelf classical-plus-RL stack.
      \item \textbf{HU2NUT-Nav-PureRL}: our decoupled navigation policy on top of the same Isaac Lab controller. As neither module has seen the other during training, this baseline measures how well our learned planner transfers to a third-party locomotion controller. In addition, this baseline showcases the improvement brought by the unified policies.
      \item \textbf{DSRNN-decouple}: composing DSRNN ($92.8\%$ success in 2D) zero-shot with the same frozen run student, consuming the ground-truth pedestrian and obstacle states.
  \end{itemize}

Each method is tested with three seeds of $500$ trials each. In addition to the metrics of Section~\ref{simulation_evaluations_navigation}, we report two humanoid-specific metrics: the fall rate ($\text{FR}$, \%) and the footstep peak force ($\text{FF}$), the mean over all footsteps of the maximum vertical foot force during each contact phase, in units of body weight (BW). Every fall episode is also counted as a collision: $\text{FR}$ is a subset of $\text{CR}$, and $\text{SR}$, $\text{CR}$ and $\text{TR}$ sum to $100\%$. We further report a social-safety metric computed from the logged trajectories at the planning rate, based on the time to collision, the time until the robot's and a pedestrian's discs would touch if both kept their current velocities: the danger frequency ($\text{DF}$, \%), the fraction of planning steps whose time to collision to some pedestrian falls below $2$ s. Unlike a pure distance margin, this metric captures how threateningly the robot approaches people: passing close is acceptable as long as the robot is not on a closing course.

Table~\ref{tableAblationUnified} compares the unified policies with their decoupled ablations and with the DWA and pure-RL baselines. The unified policies achieve the highest success rates (HU2NUT-R $97.3\%$, HU2NUT-W $97.0\%$). The decoupled ablations quantify the gain of the unified stage: $1.6$--$2.3$ points of success and a $38$--$41\%$ lower collision rate (run: $4.0\%\!\rightarrow\!2.5\%$; walk: $5.1\%\!\rightarrow\!3.0\%$). The nostate ablations attribute this gain to the integration of the low-level states rather than to the exposure to the physics during training: trained in the same coupled simulation but deprived of the locomotion-state inputs, both stay at the decoupled level (run: $95.7\%$ success and $4.0\%$ collisions, matching run-decouple; walk: $95.5\%$ and $4.5\%$), reach the goal $1.1$--$1.3$\,s later than their unified counterparts, and fall more often: run-nostate still falls ($\text{FR}=0.07\%$) whereas HU2NUT-R never does, and walk-nostate falls at $0.53\%$ against $0.33\%$ for HU2NUT-W. Only when the planner observes the locomotion state does it learn to anticipate the tracking lag and turning authority of its gait instead of treating the robot as an ideal unicycle. The learned planner itself is the larger factor: with the same locomotion controllers, DWA trails the decoupled planner by $5.2$--$5.5$ points, with failures concentrated in collisions and timeouts, the signature of short-horizon, constant-velocity prediction in dense crowds. DSRNN-decouple reaches $81.6\%$ success with $12.1\%$ collisions and $6.3\%$ timeouts --- far below both run-decouple ($95.7\%$) and HU2NUT-R ($97.3\%$) --- although it uses privileged state information unavailable on the real platform. 

The danger frequency mirrors this ordering within each locomotion pairing: the unified policies spend the fewest steps on a closing course ($\text{DF} = 2.55\%$/$2.62\%$ for HU2NUT-R/W), their decoupled counterparts approach pedestrians more often ($3.40\%$/$3.44\%$), the nostate ablations lie between ($2.85\%$/$2.68\%$) --- coupled training alone makes the planner more cautious, but without the locomotion-state inputs the caution does not convert into fewer collisions --- the DWA variants are the most aggressive ($\text{DF} = 3.86$--$4.82\%$), and DSRNN, with the highest collision rate, also spends the most time on a collision course ($\text{DF} = 4.54\%$), so the collision-rate ranking is backed by systematically larger anticipatory margins rather than luck in a few episodes. This advantage carries over to other locomotion controllers without retraining: paired with the pure-RL Isaac Lab controller, never seen during training, our planner reaches $95.8\%$ versus $91.4\%$ for DWA. Finally, the ground impact is determined by the gait rather than by the planner: the footstep peak force is about $2.76$\,BW for the run gait and $2.0$\,BW for the walk gait regardless of the high level. HU2NUT-W thus offers $27\%$ softer landings at a cost of $0.3$ points of success, while HU2NUT-R is the faster of the two ($19.92$\,s, within $0.6$\,s of the collision-prone DWA-run).

\subsection{Failure Analysis} \label{failure_analysis_sim}
\begin{figure*}[!t]
      \centering
      \includegraphics[width=0.88\textwidth]{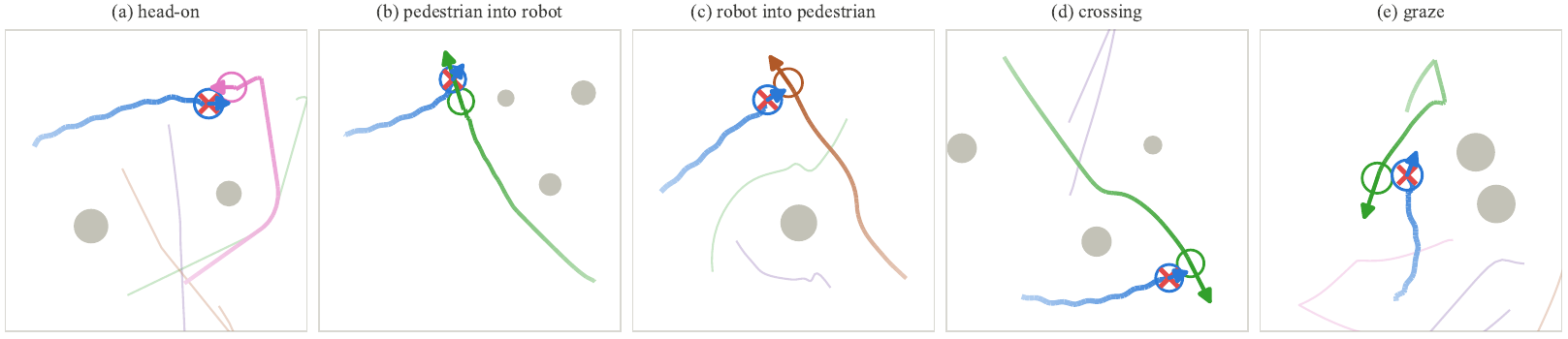}
      \caption{The five types of robot--pedestrian collisions (blue: robot; other colors: pedestrians; shading: time). (a) Head-on: opposite headings. (b) Pedestrian-into-robot: the pedestrian walks into an already braked robot. (c) Robot-into-pedestrian: only the robot approaches. (d) Crossing: transversal approach. (e) Graze: a tangential side-swipe; neither agent closes the gap.}
      \label{failure_cases} 
  \end{figure*}
In $1{,}500$ recorded evaluation episodes of each unified policy (three seeds of the Table~\ref{tableAblationUnified} protocol, reproducing its rates within seed variance), $40$ (run) and $45$ (walk) failures remain. To understand them, we classify every robot--pedestrian collision by the motion of the two agents at contact into the five types of Fig.~\ref{failure_cases}, using the gap-closing velocity components of the robot and the pedestrian along the line connecting them (approach threshold 0.1 m/s, head-on versus crossing separated at a $120^\circ$ heading difference). Fig.~\ref{failure_cases} illustrates each case with a recorded episode, showing the trajectories over the final 8 s and the velocities at contact.

HU2NUT-R fails 40 times (37 pedestrian collisions, 1 static-obstacle collision, 0 falls and 2 timeouts) and HU2NUT-W 45 times (33 pedestrian collisions, 2 static-obstacle collisions, 8 falls and 2 timeouts). The robot--pedestrian collisions split into 2 head-on, 16 pedestrian-into-robot, 11 robot-into-pedestrian, no crossing and 8 grazes for the run policy, and 2 head-on, 16 pedestrian-into-robot, 5 robot-into-pedestrian, 1 crossing and 9 grazes for the walk policy. Head-on and crossing collisions, which a planner is primarily designed to prevent, are almost absent: both policies detect frontal and transversal conflicts early and yield. Instead, pedestrian-into-robot collisions and grazes dominate (24 of 37 for run, 25 of 33 for walk): the robot has already reacted --- 30 of 37 (run) and 26 of 33 (walk) colliding robots brake to a standstill within 2 s of contact --- and is then struck by a pedestrian that does not reciprocate; about half of the contacts (17 of 37 and 17 of 33) occur on the robot's rear half. Most robot-into-pedestrian cases are not steering errors: in 10 of the 11 run cases and 3 of the 5 walk cases, the commanded speed is zero, and the 0.1--0.4 m/s contact velocity stems from the body sway of an in-place turn next to a close pedestrian. The main difference between the gaits is the walk-specific fall: 8 falls versus none for run, all without obstacle contact (nearest obstacle 0.4--1.6 m away) --- turning on the uneven terrain, six of them at the full 0.5 m/s forward command, the robot trips and tips over. In addition, the walk policy, which stops in 6.5\% of its steps versus 1.7\%, passes pedestrians more closely (median closest gap 0.43 m vs.\ 0.52 m), possibly because its longer navigation time extends its exposure inside the crowd.

The main cause of the collisions is the speed asymmetry: pedestrians walk at up to $1.0$ m/s, whereas the robot is limited to $0.5$ m/s, so once a pedestrian closes in from behind or from the side, the robot cannot outrun it; hence the contacts on its rear half. The velocity command is deliberately limited to preserve stable locomotion and soft ground contact. Indeed, in a decoupled evaluation with the maximum velocity command raised to $1.0$ m/s ($3$ seeds $\times$ $500$ trials), the success rates improve (run: $95.7\%\!\rightarrow\!96.9\%$; walk: $94.7\%\!\rightarrow\!96.6\%$), but the fall rates of both gaits double (run: $0.13\%\!\rightarrow\!0.27\%$; walk: $0.33\%\!\rightarrow\!0.73\%$) and the footstep peak forces increase by $9.0\%$ and $14.3\%$, respectively. Our future work will therefore focus on improving the robot's reactivity while preserving locomotion stability and soft ground contact.

\section{Hardware Experiments} \label{hardware_implementations}
We first introduce the humanoid navigation system and the experimental scenarios, then present a long-duration stress test with simulated pedestrians in an open space and corridor navigation among real crowds, and finally demonstrate navigation with the run gait over rough terrain.

\subsection{Hardware System and Experimental Scenarios} \label{hardware_system}

The humanoid navigation system runs on two computers: an external computer (Intel Core Ultra 5 125U), connected to the robot's network by Ethernet, runs perception, localization and navigation, while the G1's on-board computer (NVIDIA Jetson Orin NX) runs the locomotion close to the joint controllers. A Livox Mid-360 LiDAR on the robot's head delivers a scan every 100\,ms and IMU readings at 200\,Hz. LiDAR-inertial odometry (FAST-LIO) turns each scan into a pose estimate ($9.0$\,ms per scan, p99 $13.0$\,ms), and every 2.5\,s a relocalization module aligns the current scan with the prior map by iterative closest point (ICP), so the pose in the map is updated at 10\,Hz without added delay. The points of each scan that do not belong to the map are clustered into pedestrians and other objects, each represented as a disc of radius 0.3\,m, from whose positions we reconstruct a simulated 2D LiDAR scan (see Fig.~\ref{overallFramework}) to be consistent with training settings. Detection takes about $3$\,ms per scan; from the reconstructed scan the navigation policy computes a velocity command at 5\,Hz ($1.5$\,ms, at most $4.4$\,ms), and the on-board locomotion policy tracks it at 50\,Hz ($3.65$\,ms per cycle, p99 $4.8$\,ms), so every module runs well within its cycle.

\textit{Remark 3: To simplify object segmentation from LiDAR point cloud clusters, any cluster exceeding $0.6\text{ m}$ in dimension is subdivided into multiple discrete objects. Consequently, the number of detected objects reported in the following sections exceeds the actual count visible in the supplementary bird's-eye-view video.}

\begin{figure}[!t]
	\centering
	\small
	\includegraphics[width=8.5cm]{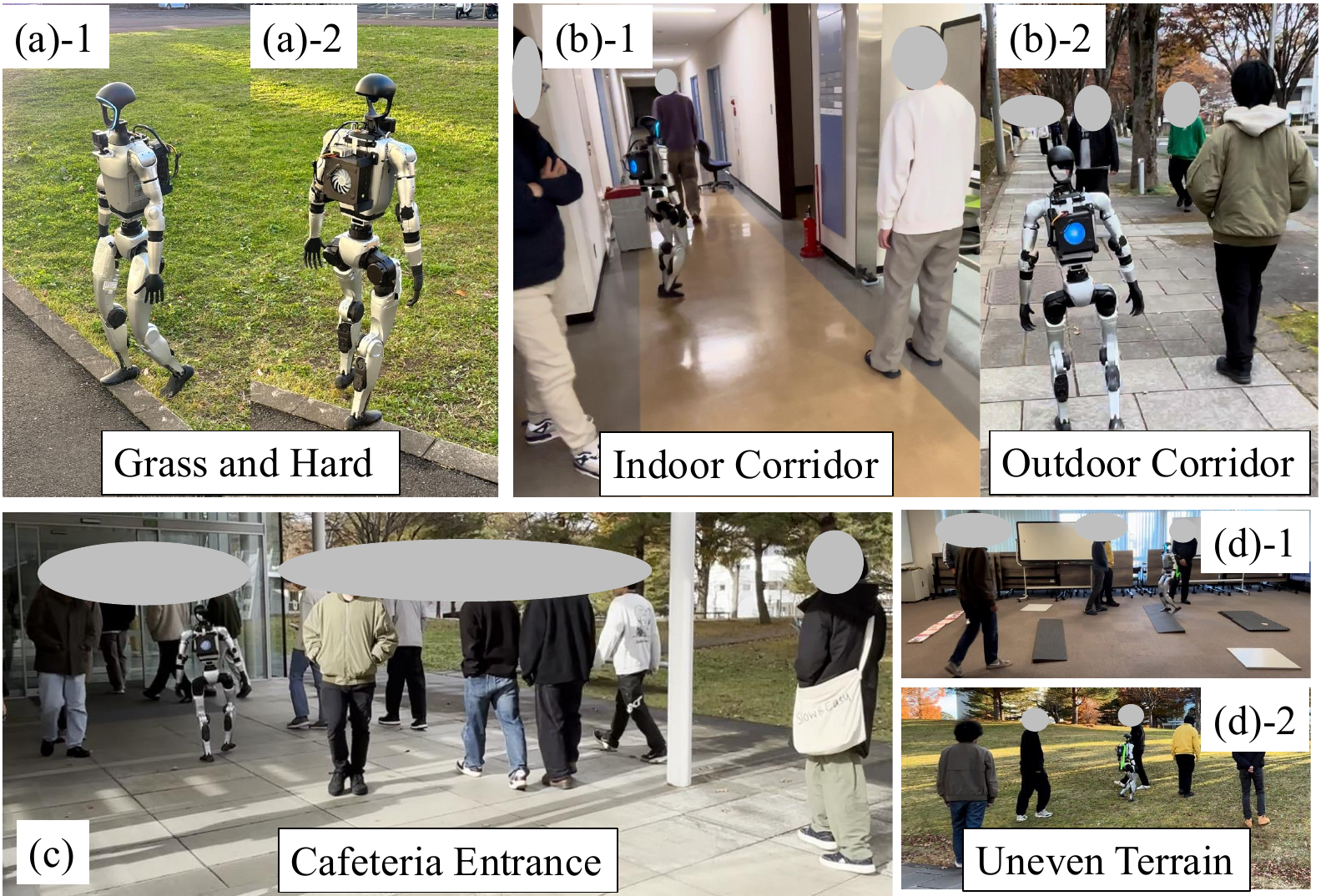}
	\caption{Hardware scenarios. (a) Grass and hard ground; (b) indoor and outdoor corridors; (c) the cafeteria entrance; (d) run gait on uneven terrain.}
	\label{hardwareScene}
\end{figure}

We conducted extensive real-world experiments in the scenes of Fig.~\ref{hardwareScene}: mixed grass and hard ground, narrow corridors, a cafeteria entrance, sloping grassy terrain and a stepping-stone path.

\subsection{Long-Duration Stress Test} \label{stress_test_hardware}
We stress-test the unified navigation policy with the walk gait, chosen for its softer ground contact and energy efficiency, in the scene of Fig.~\ref{hardwareScene}(a), which mixes hard ground and grass. The real G1 interacts with simulated pedestrians and virtual obstacles with the same configurations as in Section~\ref{simulation_nav_env_setting}. The test spans two days (Day~1: $65$ episodes over $57$ minutes; Day~2: $73$ episodes over $61$ minutes), with the locomotion controller running continuously throughout each session and only the navigation layer restarted between episodes. As summarized in Table~\ref{hardware_stress_test}, the success rate is high on Day~1 and markedly lower on Day~2, and no fall occurred during any of the 138 episodes.

\renewcommand\arraystretch{1.1}
\begin{table}[!t]
  \footnotesize
  \centering
  \caption{Navigation on the real G1 with virtual humans: count/percentage of episodes; navigation time: mean (std) over goal-reached episodes.}
  \label{hardware_stress_test}
  \begin{tabular}{lcc}
    \toprule
    Metric & Day 1 (65) & Day 2 (73) \\
    \midrule
    Success (goal, no collision)         & 61/93.8\% & 61/83.6\% \\
    Goal reached (with or w/o collision) & 64/98.5\% & 72/98.6\% \\
    Collision (any)                      & 4/6.2\%   & 12/16.4\% \\
    \quad with a virtual human           & 3/4.6\%   & 11/15.1\% \\
    \quad with a static obstacle         & 1/1.5\%   & 1/1.4\%   \\
    Timeout (40\,s)                      & 1/1.5\%   & 1/1.4\%   \\
    \midrule
    Navigation time (s)                  & 20.6 (3.4) & 20.9 (4.4) \\
    \bottomrule
  \end{tabular}
\end{table}

Replaying the recorded scenes with an ideal kinematic robot succeeds in 98.6--100\% of episodes, confirming that the gap stems from the robot's motion and velocity estimate rather than the scenes or the policy. We find that the robot speed estimated from the head-mounted LiDAR is inflated by gait-induced sway ($0.60$ m/s at a $0.5$ m/s command), so the virtual humans, which yield only to a sufficiently slow robot, often ignore it. In addition, the human-robot interaction model seen during training relies on an accurate robot velocity, so the noisy estimate further degrades the real-world performance.

The higher collision rate of the second session is consistent with its random scenes, which contained nearly twice as many four-human scenes ($18$ vs.\ $10$); such scenes are disproportionately difficult for a less reactive robot to escape.

\subsection{Real-World Corridor Navigation Among Real Crowds}
The experiments above involve only virtual pedestrians and obstacles. To demonstrate real-world applicability, we deploy our unified navigation policy on the G1 among real crowds. Throughout this article, \emph{zero-shot} refers to the simulation-to-reality step: no policy is ever fine-tuned on hardware data. 

The locomotion student and the open-space navigation policy of the stress test transfer without any adaptation; for the corridor scenes below, the navigation policy is first retrained \emph{in simulation} for the corridor geometry and then deployed, likewise without hardware fine-tuning. A corridor confines the robot and the pedestrians to a narrow passage, so we retrain the navigation policy in a corridor version of the simulator of Section~\ref{simulation_nav_env_setting}: two walls, 1.8--2.5\,m apart, confine the scene; the goal lies 8\,m down the corridor; one to three pedestrians walk back and forth at 1.0\,m/s; and up to two static obstacles, placed so that a passable gap always remains, narrow it further. Over 500 random episodes, this policy succeeds in 83.6\% of the cases (15.4\% collisions, 1.0\% timeouts or boundary violations): the narrow passage is considerably harder than the open space of Section~\ref{simulation_evaluations_navigation}. This policy is deployed in the indoor and outdoor corridors below. Retraining the same recipe in a wider corridor (3.5--3.7\,m) with denser traffic (one to five pedestrians, one or two static obstacles) raises the success rate to 95.4\%, indicating that the width of the free space, rather than the corridor setting itself, dominates the difficulty; this policy is deployed at the cafeteria entrance and in the run-gait shuttle of Section~\ref{sec:rough_terrain}.

\begin{figure*}[!t]
  \centering
  \includegraphics[width=0.85\textwidth]{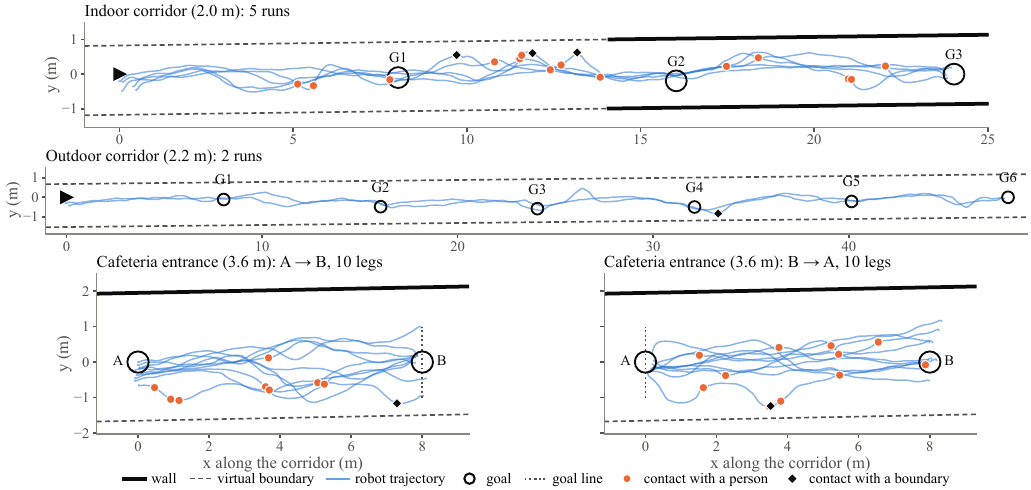}
  \caption{Top view of the three corridors with all robot trajectories, true to scale. Solid: physical walls; dashed: virtual boundaries; markers: contacts with a person (orange) or a boundary (black).}
  \label{fig:real_paths}
\end{figure*}

We evaluate the deployed policies in three real-world scenarios (Figs.~\ref{hardwareScene} and~\ref{fig:real_paths}):
\begin{itemize}
  \item \emph{Indoor corridor} (2.0\,m wide): five runs, each through three consecutive goals 8\,m apart (24\,m).
  \item \emph{Outdoor corridor} (2.2\,m wide): two runs, each through six consecutive goals 8\,m apart (48\,m).
  \item \emph{Cafeteria entrance} (3.6\,m wide): 20 runs in which the robot shuttles between two points, A and B, 8\,m apart.
\end{itemize}
The corridor boundaries are defined in a prior LiDAR map. Where no physical wall exists, the boundary is virtual: in the hall at the start of the indoor route, on both sides of the outdoor corridor, and on the open side of the cafeteria corridor. The robot perceives virtual boundaries like walls, whereas pedestrians may cross them.

\paragraph{Contacts}
We count a contact with a person when the distance between the center of the robot and that of an object detected inside the corridor falls below 0.6\,m, both being modeled as discs of radius 0.3\,m (the collision criterion used in training), and a contact with a boundary when the robot's center comes within 0.3\,m of it. These are contacts between the models, not measured physical touches: at the observed distances of 0.53--0.60\,m, about 5--15\,cm typically remains between the bodies. The $0.6$\,m threshold is thus a conservative personal-space criterion carried over from training, and the per-distance contact rates below should be read against this criterion rather than as physical collision counts.

\renewcommand\arraystretch{1.1}
\begin{table}[t]
  \footnotesize
  \centering
  \caption{Real-world corridor navigation. A near miss is a pass at $0.6$--$0.75$\,m center-to-center; a leg is the $8$\,m between consecutive goals. Contact is defined by a distance threshold ($0.6\text{ m}$ between the robot and a human, and $0.3\text{ m}$ to the environment boundary) rather than physical collision.}
  \label{tab:real_corridor}
  \setlength{\tabcolsep}{3pt}
  \begin{tabular}{lccc}
    \toprule
                                            & Indoor       & Outdoor         & Cafeteria \\
    \midrule
    Corridor width (m)                      & 2.0          & 2.2             & 3.6 \\
    Runs / legs                             & 5/15         & 2/12            & 20/20 \\
    Goals reached                           & 15/15        & 12/12           & 20/20 \\
    Distance traveled (m)                  & 123          & 98              & 163 \\
    Time per leg (s), mean                  & 17.1         & 16.2            & 17.1  \\
    Time per leg (s), range                 & 15.6--19.6   & 15.4--18.4      & 15.2--20.6 \\
    Detected objects, mean (max)            & 4.5 (17)     & 5.5 (12)        & 6.4 (21) \\
    Steps with more than 5 objects          & 28 \%        & 49 \%           & 51 \% \\
    Near misses                             & 17           & 12              & 45 \\
    Contacts with people                    & 15           & 0               & 19 \\
    Contacts with boundaries                & 3            & 1               & 2 \\
    Contacts with people per 100\,m         & 12.2         & 0               & 11.7 \\
    \bottomrule
  \end{tabular}
\end{table}

\begin{figure*}[!t]
  \centering
  \includegraphics[width=0.9\textwidth]{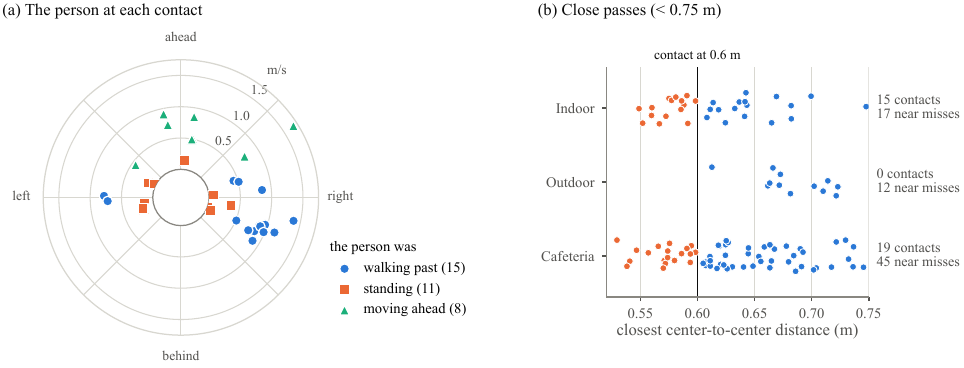}
  \caption{Contacts with people. (a) The 34 contacts by bearing relative to the robot's heading (ahead is up) and walking speed (radius; inner ring $0$\,m/s). (b) Closest distance of every pass below $0.75$\,m; a contact (orange) is below $0.6$\,m, the training collision distance.}
  \label{fig:real_contacts}
\end{figure*}

\paragraph{Results}
Table~\ref{tab:real_corridor} summarizes the 27 runs. The robot reached all 47 goals, traveling 384\,m in total, and an 8\,m leg took 16.2--17.1\,s on average, close to the 16.0\,s required at the maximum speed of 0.5\,m/s. In three of the 20 cafeteria legs, all from A to B, the robot did not enter the 0.3\,m goal circle but crossed the goal line beside B, which also counts as reaching the goal (Fig.~\ref{fig:real_paths}); video from a fixed camera shows that in these three legs the localization near B was offset sideways by 0.3--0.45\,m, whereas in all other legs it agreed with the video within 0.1\,m. The crowds exceeded the training distribution: more than five objects were inside the corridor in 28--51\% of the steps, and up to 21 at once, whereas training episodes contain at most three walking pedestrians and two static obstacles. The indoor and cafeteria runs had similar rates of contacts with people (12.2 and 11.7 per 100\,m), while the outdoor runs had none and only one close pass under 0.65\,m, possibly because pedestrians could walk outside the virtual boundaries there and had no need to squeeze past the robot. 

\paragraph{Analysis of the contacts}
Three quantities should be distinguished: geometric contacts under the navigation model (the 0.6\,m criterion), the estimated body-to-body clearance (5--15\,cm at the observed distances), and visually verified physical touches. The 34 geometric contacts were shallow and brief: the distance fell 0.2--7.1\,cm (median 2.6\,cm) below the 0.6\,m threshold for 0.2--0.8\,s, Fig.~\ref{fig:real_contacts}(b) reports the full minimum-clearance distribution of every close pass, and in the videos of 12 contacts no physical touch is visible. In 25 contacts, the person was beside or behind the robot, at least 60$^\circ$ off its heading (Fig.~\ref{fig:real_contacts}(a)). We identify three main causes. 

First, pedestrians walking close past a robot that cannot give way: most of those walking past moved at 0.75--1.4\,m/s, faster than the robot's 0.5\,m/s maximum, and the policy can stop and turn but cannot step back or sideways; in 13 contacts the robot had already stopped, and the pedestrian closed the remaining gap. The supplementary videos demonstrate scenarios in which pedestrians intentionally and abruptly obstructed the robot's path, leaving the G1 no room to avoid them safely. 

Second, a small learned margin under real-world uncertainty: the training penalty for passing within 0.5\,m of an obstacle is weak compared with the reward for progress, so the policy passes just outside the collision distance, while the gait-induced sway of the head-mounted LiDAR (5.9\,cm RMS about its 1\,s average), detection jitter and the 0.4--0.7\,s between a scan and the robot's response shift that distance by a few centimeters; 18 of the 34 contacts disappear when the robot's position is averaged over 1\,s. 

Third, crowds beyond the training distribution: real pedestrians stood still (11 contacts), walked in groups and did not always give way, unlike the walking, reactive pedestrians seen in training; five contacts occurred within 1.5\,m of a start point, and in two legs pedestrians standing on the goal made the robot detour around it. In one case, however, the robot approached a standing pedestrian head-on, whom it had observed for at least 5\,s, and turned away only in the last second. The six boundary contacts occurred only at virtual boundaries, were at most 6\,cm deep, and all disappear under 1\,s averaging; physical structures in the map were never closer than 0.27\,m to the robot's center.

These findings suggest two improvements: training with denser crowds that include standing, grouped and non-yielding pedestrians, and a larger safety margin, combined with perception errors injected during training.

\subsection{Navigation Over Rough Terrain}
\label{sec:rough_terrain}
As shown in Section~\ref{simulation_evaluations_unify}, the run gait is more stable than the walk gait on challenging terrain. This section demonstrates its sim-to-real transfer: shuttle experiments in which the unified navigation policy with the run gait is deployed among real people, over terrain the navigation policy cannot explicitly perceive.

\paragraph{Setup}
The corridor, set up in a meeting room, was 3.6\,m wide, with virtual boundaries on both sides and two points, A and B, 8\,m apart (Fig.~\ref{hardwareScene}(d)); the robot ran the wide-corridor navigation policy of the previous subsection. Several mats forming 5\,cm high ramps lay on the floor. Since the detection ignores points less than about 0.2\,m above the ground, the navigation policy did not perceive the ramps, and the robot crossed them repeatedly, relying on the locomotion policy alone. In about ten minutes, the robot completed 14 consecutive legs, seven in each direction, while people stood in and walked across the corridor.

\begin{figure*}[!t]
  \centering
  \includegraphics[width=0.88\textwidth]{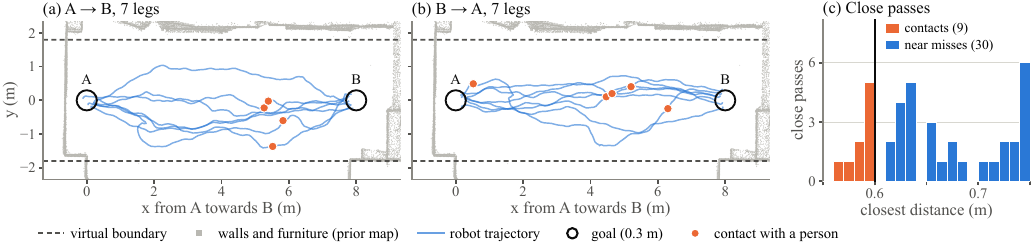}
  \caption{Shuttle navigation with the run gait in a meeting room, true to scale. (a) The seven legs from A to B and (b) from B to A, with the prior map (gray), virtual boundaries (dashed) and person contacts (orange). (c) Closest distance of every pass below $0.75$\,m (contact: below $0.6$\,m).}
  \label{fig:run_shuttle}
\end{figure*}

\paragraph{Results}
Over the 14 legs ($115$\,m in total), the robot reached all 14 goals without a fall, and every leg ended inside the 0.3\,m goal circle. A leg took 18.1\,s on average ($15.6$--$24.4$\,s). The crowd put the robot under regular pressure: on average 4.8 objects were inside the corridor (at most 10, with more than five objects in $27\%$ of the planning steps), producing 30 near misses (26.1 per 100\,m). The robot made 9 contacts with people (7.8 per 100\,m) and none with the boundaries.

\paragraph{Analysis of the contacts}
Eight of the nine contacts occurred in the middle of the corridor, where people stood or crossed (Fig.~\ref{fig:run_shuttle}(a,b)), and their causes are those already identified in the corridor experiments: four were with people moving in front of the robot, in each of which the policy had already commanded a stop to yield to pedestrians who kept moving; four were with people standing beside or behind the robot; and one was with a pedestrian walking past in the rear sector. Due to the inflated contact threshold ($0.6\text{ m}$), zero physical collisions occurred across all legs. In sum, run-gait navigation transfers to hardware zero-shot: the robot reached every goal among real people, and crossed the unperceived ramps without a fall.

\paragraph{Grassy slope and stepping stones}
To further showcase its real-world applicability, we also deployed the navigation policy with the run gait on a grassy slope (Fig.~\ref{hardwareScene}(d)) and on a stepping-stone path (Fig.~\ref{introductionFigure}); these runs are shown in the accompanying video.

\section{Discussion} \label{discussions}
This section discusses what the results imply for the design choices, current limitations, and future directions.

\textbf{Choice of gait.} The walk gait is more energy-efficient and lands more softly, but in simulation it occasionally trips on uneven terrain while turning, whereas the run gait never fell. The hardware experiments reflect the same trade-off: the walk gait carried the stress test and the corridor runs, while the run gait crossed 5\,cm ramps unseen by the navigation policy. Since our navigation policy works with different locomotion controllers (Table~\ref{tableAblationUnified}), a natural extension is to let the high level switch or blend the gait-specific policies online according to the terrain.

\textbf{Reactivity in crowds.} In simulation and on the hardware alike, most of the remaining contacts are not head-on or crossing conflicts but pedestrians closing in from the side or from behind, often after the robot has already stopped. The robot moves forward at no more than 0.5\,m/s and cannot step back or sideways. Extending the action space with lateral and backward velocities is therefore a promising direction to enhance reactivity in crowds.

\textbf{Crowd model.} Real crowds were larger, and people stood still, walked in groups and did not always give way. The policy still reached every goal, but these behaviors account for contacts, so deployment in busy public spaces calls for training with denser and more heterogeneous crowds, including standing, grouped and non-yielding pedestrians.

\textbf{Safety.} In the current framework, collision and fall avoidance are encouraged through reward shaping and validated empirically across extensive trials. However, purely learning-based policies do not provide formal safety guarantees. Integrating model-based safety filters to ensure collision- and fall-free execution in both simulation and the real world remains an important direction for future work.

\section{Conclusion} \label{conclusions}
This article presented HU2NUT, a hierarchical DRL framework for human-aware humanoid navigation over uneven terrain. Its two-stage training comprises four learning pipelines: a teacher locomotion policy guided by human motion primitives and privileged terrain information; a student policy distilled from it for onboard sensing; a navigation policy that maps sequential LiDAR scans to velocity commands; and a unified policy that extends it with the student's proprioceptive states, implicit terrain features and a fall penalty. Future work will improve the reactivity to aggressive pedestrians while preserving stable locomotion and soft ground contact, and train with denser, more heterogeneous crowds. Adaptively switching navigation gaits will be another future direction.

\bibliography{references}

\end{document}